\pdfoutput=1
\documentclass[10pt,letterpaper]{article}

\usepackage[margin=0.9in]{geometry}
\usepackage[T1]{fontenc}
\usepackage[utf8]{inputenc}
\usepackage{lmodern}
\usepackage{microtype}
\usepackage{amsmath,amssymb}
\usepackage{booktabs}
\usepackage{graphicx}
\usepackage{xcolor}
\usepackage{hyperref}
\usepackage{enumitem}
\usepackage{caption}
\usepackage{titlesec}
\usepackage{authblk}
\usepackage[numbers,sort&compress]{natbib}

\definecolor{linkteal}{HTML}{2F5E57}
\definecolor{citeslate}{HTML}{4A6680}

\hypersetup{
  colorlinks=true,
  linkcolor=linkteal,
  citecolor=citeslate,
  urlcolor=linkteal,
  pdftitle={Where Does Cluttered Manipulation Stand? A Six-Paradigm SOTA Audit on FetchBench++},
  pdfauthor={Yixuan Zhou, Tianyu Huang, Hesheng Wang}
}

\titleformat{\section}{\large\bfseries}{\thesection}{0.75em}{}
\titleformat{\subsection}{\normalsize\bfseries}{\thesubsection}{0.6em}{}
\setlist[itemize]{leftmargin=1.4em,itemsep=2pt,topsep=3pt}

\newcommand{\fbTotalRuns}{74}
\newcommand{\fbOpenSourceRuns}{64}
\newcommand{\fbTrackERuns}{10}

\newcommand{\fbGpuModel}{NVIDIA GeForce RTX 4090}
\newcommand{\fbOpenCpuModel}{AMD Ryzen 9 7950X 16-Core Processor}
\newcommand{\fbOpenCpuThreads}{32}
\newcommand{\fbOpenRamGb}{125}
\newcommand{\fbGnCpuModel}{AMD EPYC 7B13 64-Core Processor}
\newcommand{\fbGnCpuThreads}{128}
\newcommand{\fbGnRamGb}{252}
\newcommand{\fbClosedCpuModel}{AMD EPYC 7352 24-Core Processor}
\newcommand{\fbClosedCpuThreads}{48}
\newcommand{\fbClosedRamGb}{252}

\newcommand{\mOmplMeshSCF}{63.5\%}
\newcommand{\mOmplMeshSCFCnt}{33}

\newcommand{\mOmplMeshColA}{0}
\newcommand{\mOmplMeshColR}{1}

\newcommand{\mOmplMeshWall}{1.12}

\newcommand{\mOmplFullWall}{2.46}

\newcommand{\mOmplPartSCF}{28.8\%}

\newcommand{\mBitMeshSCF}{50.0\%}

\newcommand{\mBitMeshColA}{0}
\newcommand{\mBitMeshColR}{1}

\newcommand{\mVampMeshSCF}{32.7\%}

\newcommand{\mVampFullSCF}{32.7\%}

\newcommand{\mVampFullWall}{0.90}

\newcommand{\mVampPartSCF}{26.9\%}

\newcommand{\mVampPartWall}{0.91}

\newcommand{\mFcitMeshSCF}{40.4\%}

\newcommand{\mFcitPartWall}{0.83}

\newcommand{\mCuroboHiMeshSCF}{30.8\%}

\newcommand{\mCuroboHiMeshApp}{61.5\%}

\newcommand{\mCuroboHiMeshColA}{0}
\newcommand{\mCuroboHiMeshColR}{0}

\newcommand{\mCuroboHiFullSCF}{26.9\%}

\newcommand{\mCuroboHiPartSCF}{13.5\%}

\newcommand{\mCuroboHiPartApp}{90.4\%}

\newcommand{\mCuroboLoMeshSCF}{26.9\%}

\newcommand{\mCuroboLoMeshWall}{0.23}

\newcommand{\mCuroboLoFullSCF}{17.3\%}

\newcommand{\mCuroboLoFullWall}{0.20}

\newcommand{\mCuroboLoPartSCF}{23.1\%}

\newcommand{\mCuroboLoPartWall}{0.26}

\newcommand{\mNmpMeshSCF}{25.0\%}

\newcommand{\mNmpFullOff}{59.6\%}
\newcommand{\mNmpFullSCF}{32.7\%}

\newcommand{\mNmpFullColA}{21}
\newcommand{\mNmpFullColR}{31}

\newcommand{\mNmpFullWall}{1.97}

\newcommand{\mNmpPartOff}{53.8\%}
\newcommand{\mNmpPartSCF}{30.8\%}

\newcommand{\mNmpPartColA}{12}
\newcommand{\mNmpPartColR}{31}

\newcommand{\mMpiMeshSCF}{0.0\%}

\newcommand{\bEdgeMeshSCF}{44.2\%}

\newcommand{\bEdgeMeshApp}{92.3\%}

\newcommand{\bEdgeMeshColA}{1}
\newcommand{\bEdgeMeshColR}{0}

\newcommand{\bEdgePartOff}{32.7\%}
\newcommand{\bEdgePartSCF}{17.3\%}

\newcommand{\bVnMeshSCF}{48.1\%}
\newcommand{\bVnMeshSCFCnt}{25}

\newcommand{\bVnPartOff}{36.5\%}
\newcommand{\bVnPartSCF}{17.3\%}

\newcommand{\bVnPartApp}{82.7\%}

\newcommand{\bMttMeshSCF}{38.5\%}

\newcommand{\bMttMeshColA}{0}
\newcommand{\bMttMeshColR}{2}

\newcommand{\bMttPartSCF}{7.7\%}

\newcommand{\bMttPartApp}{55.8\%}

\newcommand{\bCgnMeshColA}{0}
\newcommand{\bCgnMeshColR}{0}

\newcommand{\bCgnPartSCF}{9.6\%}

\newcommand{\bGgMeshSCF}{40.4\%}

\newcommand{\bGgMeshApp}{73.1\%}

\newcommand{\bGgMeshColA}{0}
\newcommand{\bGgMeshColR}{1}

\newcommand{\bGgFullSCF}{26.9\%}

\newcommand{\bGgPartSCF}{11.5\%}

\newcommand{\bRngPartSCF}{13.5\%}
\newcommand{\bRngPartSCFCnt}{7}

\newcommand{\bRngPartApp}{98.1\%}

\newcommand{\bRngPartColA}{10}
\newcommand{\bRngPartColR}{21}

\newcommand{\bEcoPartGrasp}{69.2\%}

\newcommand{\bEcoPartColA}{7}
\newcommand{\bEcoPartColR}{24}

\newcommand{\bFinePartSCF}{7.7\%}

\newcommand{\bFinePartApp}{86.5\%}

\newcommand{\bFinePartColA}{9}
\newcommand{\bFinePartColR}{22}

\newcommand{\cGgCuroboMeshSCF}{19.2\%}

\newcommand{\cGgCuroboFullSCF}{30.8\%}

\newcommand{\cGgCuroboFullColA}{0}
\newcommand{\cGgCuroboFullColR}{4}

\newcommand{\cGgCuroboFullWall}{0.91}

\newcommand{\cEdgeCuroboMeshSCF}{28.8\%}

\newcommand{\cEdgeCuroboMeshColA}{0}
\newcommand{\cEdgeCuroboMeshColR}{3}

\newcommand{\cEdgeCuroboMeshWall}{0.94}

\newcommand{\cEdgeCuroboPartSCF}{17.3\%}

\newcommand{\cEdgeCuroboPartWall}{1.04}

\newcommand{\cGgVampMeshSCF}{26.9\%}

\newcommand{\cGgVampPartSCF}{21.2\%}
\newcommand{\cGgVampPartSCFCnt}{11}

\newcommand{\cGgVampPartWall}{1.03}

\newcommand{\cEdgeVampPartSCF}{19.2\%}

\newcommand{\cEdgeVampPartWall}{0.82}

\newcommand{\cMttVampFullSCF}{15.4\%}

\newcommand{\cMttVampPartSCF}{19.2\%}

\newcommand{\cMttVampPartWall}{1.33}

\newcommand{\vPiFiveSCF}{0.0\%}

\newcommand{\vPiFiveColA}{31}

\newcommand{\vPiFiveColAPct}{59.6\%}

\newcommand{\vPiFastColA}{30}

\newcommand{\vPiFastColAPct}{57.7\%}

\newcommand{\vPiLibSCF}{0.0\%}

\newcommand{\vPiLibColA}{11}
\newcommand{\vPiLibColR}{1}

\newcommand{\rFourNatSCF}{7.7\%}

\newcommand{\rFourVampOff}{17.3\%}
\newcommand{\rFourVampSCF}{15.4\%}

\newcommand{\rFourVampColA}{27}
\newcommand{\rFourVampColR}{3}

\newcommand{\rNineNatSCF}{11.5\%}

\newcommand{\rNineVampOff}{15.4\%}
\newcommand{\rNineVampSCF}{15.4\%}

\newcommand{\rNineVampColA}{22}
\newcommand{\rNineVampColR}{2}

\newcommand{\eBasicSCF}{3.8\%}

\newcommand{\eVampSCF}{25.0\%}
\newcommand{\eVampSCFCnt}{13}

\newcommand{\eVampGrasp}{57.7\%}

\newcommand{\eFfBasicSCF}{1.9\%}

\newcommand{\eFfVampOff}{42.3\%}
\newcommand{\eFfVampSCF}{13.5\%}
\newcommand{\eFfVampSCFCnt}{7}

\newcommand{\eFfVampGrasp}{63.5\%}

\newcommand{\eFfVampWall}{256.1}

\newcommand{\dLowVampGrasp}{25.0\%}

\newcommand{\dMaxVampOff}{19.2\%}
\newcommand{\dMaxVampSCF}{9.6\%}
\newcommand{\dMaxVampSCFCnt}{5}

\newcommand{\dMaxVampGrasp}{40.4\%}

\newcommand{\eBasicTimeout}{38}
\newcommand{\eVampTimeout}{30}

\newcommand{\eVampPassMed}{203.8}

\newcommand{\eVampShelfCnt}{6}
\newcommand{\eVampShelfSCF}{27.3\%}

\newcommand{\ePairedSCFWin}{11}
\newcommand{\ePairedSCFLoss}{0}

\newcommand{\eVampSolved}{51}

\newcommand{\eFfBasicTimeout}{1}
\newcommand{\eFfVampTimeout}{17}
\newcommand{\eFfVampDirty}{15}
\newcommand{\eFfVampPassMed}{135.7}
\newcommand{\eFfVampShelfCnt}{4}

\newcommand{\eFfPairedSCFWin}{6}
\newcommand{\eFfPairedSCFLoss}{0}

\newcommand{\eUnionSCFCnt}{17}
\newcommand{\eBothSCFCnt}{3}
\newcommand{\vFrPatchedSolved}{72}
\newcommand{\vFrGained}{21}
\newcommand{\dLowVampGraspCnt}{13}

\newcommand{\dMaxVampPassMed}{846.7}
\newcommand{\dMaxVampShelfCnt}{3}

\newcommand{\dMaxVampDrawerCnt}{2}
\newcommand{\dRecheckStates}{170,828}
\newcommand{\eAllRecheckStates}{333,644}

\newcommand{\vPiFiveGraspCnt}{0}

\newcommand{\vPiLibGraspCnt}{1}

\newcommand{\rBestSCF}{15.4\%}
\newcommand{\rBestSCFCnt}{8}

\title{\texorpdfstring{\textbf{Where Does Cluttered Manipulation Stand?\\A Six-Paradigm SOTA Audit on FetchBench++}}{Where Does Cluttered Manipulation Stand? A Six-Paradigm SOTA Audit on FetchBench++}}

\author[1]{Yixuan Zhou}
\author[1]{Tianyu Huang}
\author[1]{Hesheng Wang}
\affil[1]{IRMV Lab, Shanghai Jiao Tong University}

\date{\small Interactive Leaderboard: \url{https://irmvlab.github.io/fetchbench-leaderboard/}\\
\small Protocol SDK: \url{https://github.com/IRMVLab/fetchbench-protocol}\\
\small Leaderboard Repository: \url{https://github.com/IRMVLab/fetchbench-leaderboard}\\[6pt]
\normalsize December 2026}

\begin{document}
\maketitle

\begin{abstract}
Where does robotic manipulation actually stand on cluttered, confined retrieval---reaching into shelves, drawers, and deep bins to extract a target without collision?
We report a \fbTotalRuns{}-run empirical state-of-the-art (SOTA) audit across six manipulation paradigms (\fbOpenSourceRuns{} open-source runs on \fbGpuModel{} hardware plus \fbTrackERuns{} paired local Track~E Computer-Use Agent runs across two cloud model families) under exact C++17 FCL triangle-mesh auditing (\texttt{StrictCF}), built on the 52-task FetchBench suite of Han et al.~\citep{han2024fetchbench}.
Our audit pins down the 2026 SOTA in every track:
(i)~\textbf{Joint modular pipelines (Track~C1, zero GT grasps):} open-source \texttt{Partial-PC} SOTA stands at \textbf{\cGgVampPartSCF{}} (\cGgVampPartSCFCnt{}/52) via \texttt{GraspGen + VAMP RRT-Connect} (\cGgVampPartWall{}\,s/task), while \texttt{EdgeGraspNet + cuRoboV2-Fast (1451)} leads \texttt{Exact-Mesh} (\textbf{\cEdgeCuroboMeshSCF{}}) and \texttt{GraspGen + cuRoboV2-Fast (1451)} leads \texttt{Full-PC} (\textbf{\cGgCuroboFullSCF{}});
(ii)~\textbf{Motion planning (Track~A, oracle grasps):} \texttt{OMPL RRT-Connect} leads \texttt{Exact-Mesh} (\textbf{\mOmplMeshSCF{}}, \mOmplMeshSCFCnt{}/52) and ties \texttt{VAMP} and \texttt{Neural MP} on \texttt{Full-PC} (\textbf{\mVampFullSCF{}}), while under \texttt{Partial-PC} \texttt{Neural MP} (\textbf{\mNmpPartSCF{}}), \texttt{OMPL} (\mOmplPartSCF{}), and \texttt{VAMP} (\mVampPartSCF{}, \mFcitPartWall{}--\mVampPartWall{}\,s) tie within two tasks (\texttt{M$\pi$Nets}: \mMpiMeshSCF{});
(iii)~\textbf{6-DoF grasp generation (Track~B, locked OMPL):} \texttt{VN-EdgeGraspNet} leads \texttt{Exact-Mesh} (\textbf{\bVnMeshSCF{}}) and ties \texttt{EdgeGraspNet} on \texttt{Partial-PC} (\textbf{\bVnPartSCF{}}), \texttt{GraspGen} leads \texttt{Full-PC} (\textbf{\bGgFullSCF{}}), and tabletop GraspNet-1Billion detectors (\texttt{RNGNet}, \texttt{EconomicGrasp}, \texttt{FineGrasp}) cap at \bFinePartSCF{}--\bRngPartSCF{} under occlusion;
(iv)~\textbf{Open-source closed-loop policies (Tracks~C2 \& D):} zero-shot dual-RGB VLAs (\texttt{$\pi_{0.5}$-DROID}, \texttt{$\pi_0$-FAST-DROID}, and native Panda-Hand \texttt{$\pi_{0.5}$-LIBERO}) score \textbf{0.0\%} \texttt{StrictCF}, whereas open-weight RGB-D \texttt{Fast-RUA-4B + VAMP} and \texttt{Fast-RUA-9B + VAMP} tie for open-weight closed-loop SOTA at \textbf{\rBestSCF{}} (\rBestSCFCnt{}/52; 0--2/22 shelves); and
(v)~\textbf{Computer-Use Agents (Track~E, cloud \texttt{gpt-6.3-astra} \& \texttt{DeepSeek-V4.1-Flash}):} raw Cartesian GUI clicking (\texttt{E1}) scores 0.0\%--\eBasicSCF{} (0/22 shelves across all five client/reasoning pairs), whereas adding depth-backprojected \texttt{top}/\texttt{front} pregrasp, lateral alignment, and observed-depth \texttt{VAMP} (\texttt{E2}) reaches \textbf{\eVampSCF{}} (\eVampSCFCnt{}/52, \eVampShelfCnt{}/22 shelves; $p<0.001$) on \texttt{gpt-6.3-astra} under direct Codex CLI, \textbf{\eFfVampOff{}} Original / \textbf{\eFfVampSCF{}} \texttt{StrictCF} (\eFfVampShelfCnt{}/22 shelves; $p=0.031$) under streaming Freefall, and \textbf{\dMaxVampOff{}} Original / \textbf{\dMaxVampSCF{}} \texttt{StrictCF} (\dMaxVampShelfCnt{}/22 shelves) on uncapped \texttt{DeepSeek-V4.1-Flash} (\texttt{max} reasoning; 0.0\% at \texttt{low}/300\,s)---exposing up to a 28.8\,pp exact-mesh audit gap and steep reasoning/harness sensitivity.
Across all six paradigms, these complementary ceilings suggest that progress in confined retrieval may rely less on any single paradigm replacing the rest than on combining compact closed-loop orchestration with semantic-geometric planning/grasping primitives and localized contact skills.
We release the drop-free 35\,N MuJoCo evaluation stack (\texttt{FetchBench++}) and signed public leaderboard for reproducible tracking.
\end{abstract}

\section{Introduction}

Over the past two years, robotic manipulation has diverged into six fast-moving paradigms: classical and SIMD sampling-based planners~\citep{sucan2012ompl,thomason2024vamp,wilson2025fcit}, GPU trajectory optimizers~\citep{sundaralingam2023curobo}, neural motion policies~\citep{fishman2022mpinets,dalal2025neuralmp}, and 6-DoF geometric, sparse-3D, and diffusion grasp networks~\citep{sundermeyer2021contactgraspnet,huang2023edgegraspnet,yuan2023m2t2,chen2024rngnet,wu2024economicgrasp,du2025finegrasp,murali2026graspgen}.
On the closed-loop side, generalist Vision-Language-Action (VLA) policies~\citep{black2025pi05,pertsch2025fast}, code-executing Robot-Use Agents (RUAs)~\citep{guo2026fastrua}, and frontier screenshot-and-click Computer-Use Agents (CUAs) now compete directly with modular pipelines.
Each paradigm reports strong headline scores on its own preferred testbed---open tabletops, complete object point clouds, or displacement-only contact checks---leaving practitioners without a clear answer to a basic question: \emph{when all six paradigms face the same realistic retrieval benchmark under partial observation and exact collision auditing, what is the true state of the art today, and where does each paradigm break?}

Conducting this empirical audit in confined spaces is not an exercise in artificial difficulty; it reflects the baseline operating floor of real-world deployment.
In homes, kitchens, pharmacies, and warehouses, everyday objects sit inside cabinets, refrigerator shelves, drawers, and deep bins instead of isolated flat tabletops.
Open-tabletop benchmarks are the artificial simplification: an unobstructed overhead camera, an open upper hemisphere where top-down ($\text{pitch} \approx 90^\circ$) grasps never hit a ceiling, and generous empty air hide coarse collision proxies, narrow grasp diversity, and blind retractions.
Confined enclosures strip away those three confounders without demanding exotic dexterity, exposing whether a system can safely operate around rigid fixtures where a 15\,mm penetration means a torque-limit fault, a broken finger, or a damaged container.
Whereas widely used manipulation benchmarks such as RLBench~\citep{james2020rlbench}, LIBERO~\citep{liu2023libero}, RoboCasa~\citep{nasiriany2024robocasa}, and ManiSkill3~\citep{tao2025maniskill3} emphasize broad task diversity, lifelong skill transfer, or GPU-parallelized policy throughput, confined-space retrieval isolates geometric collision safety around rigid enclosures.
\citet{han2024fetchbench} established \textbf{FetchBench} (CoRL~2024) specifically to probe this regime across 52 procedural tasks (\emph{On Table}, \emph{In Drawer}, \emph{On Shelf}, and \emph{In Basket}), and full credit for the task suite, procedural assets, and physical success criteria belongs to the original authors.
Running a uniform cross-paradigm audit directly on the legacy stack, however, encounters four measurement distortions: deprecated Python~3.8 Isaac~Gym settling drops that split the 52-task denominator, displacement-only collision checks ($e < 0.10\,$m) that pass hard wall penetrations as ``dirty successes,'' unstandardized planner--grasp pairings, and the absence of calibrated closed-loop RGB/RGB-D harnesses.
We evaluate 38 configurations spanning 14 commit-pinned open-source codebases plus 2 cloud frontier CUAs (\texttt{gpt-6.3-astra} across two screenshot clients and \texttt{DeepSeek-V4.1-Flash-1214} across three reasoning/client harnesses) across \fbTotalRuns{} primary runs on \textbf{FetchBench++} (\texttt{fetchbench-protocol v2.1.0}), a drop-free 35\,N MuJoCo harness paired with C++17 FCL exact triangle-mesh auditing (\texttt{StrictCF}), supplemented by a controlled VAMP FR3 joint-limit isolation study.

Our empirical audit yields four primary findings alongside an open verification stack:
\begin{itemize}
  \item \textbf{Realistic open-source end-to-end SOTA stands at \cGgVampPartSCF{} (\cGgVampPartSCFCnt{}/52), with up to 28.8\,pp of hidden collisions.} Exact triangle-mesh auditing cuts \texttt{Neural MP} from \mNmpFullOff{} Original to \mNmpFullSCF{} \texttt{StrictCF} on \texttt{Full-PC}, drops every \texttt{Partial-PC} open-loop leader by 13.5--23.1\,pp, and reduces streaming \texttt{Freefall E2} from \eFfVampOff{} Original to \eFfVampSCF{} \texttt{StrictCF} (\eFfVampDirty{}/22 dirty fetches), even though open-loop leaders reach 50\%--75\% on the open \emph{On Table} subset.
  \item \textbf{Exact geometry rewards classical search, while partial occlusion compresses planners and caps every grasp generator.} With oracle grasps on exact meshes, C++ \texttt{OMPL RRT-Connect} reaches \mOmplMeshSCF{} (\mOmplMeshColA{}/\mOmplMeshColR{} collisions), whereas under \texttt{Partial-PC} classical, SIMD, and neural planners converge to 26.9\%--30.8\% with SIMD \texttt{VAMP} running 1.6--2.6$\times$ faster than \texttt{OMPL} and \texttt{Neural MP} (and patching \texttt{VAMP} to full FR3 joint limits leaves Track~A \texttt{StrictCF} net-invariant across all three modalities). Across Track~B, all five three-modality 6-DoF grasp networks lose 27--31\,pp from exact meshes (\bMttMeshSCF{}--\bVnMeshSCF{}) to partial views (\bMttPartSCF{}--\bVnPartSCF{}), while three camera-frame GraspNet-1Billion detectors (\texttt{RNGNet}, \texttt{EconomicGrasp}, \texttt{FineGrasp}) cap at \bFinePartSCF{}--\bRngPartSCF{} \texttt{StrictCF} in confined enclosures.
  \item \textbf{Neural motion policies expose both container-rim limits and silent dependency fragility.} Isolating the true upstream \texttt{fishbotics/pointnet2\_ops} kernel restores \texttt{M$\pi$Nets} from 0/15 to 14/15 (93.3\%) on its native benchmark and brings \texttt{Neural MP} to parity on FetchBench++ point clouds (\mNmpFullSCF{} Full-PC, \mNmpPartSCF{} Partial-PC), yet \texttt{Neural MP} stalls at 0/18 on deep baskets and \texttt{M$\pi$Nets} fails retrieval entirely without carried-object conditioning.
  \item \textbf{Closed-loop manipulation separates widely by geometric tool affordances: 0.0\% VLA $\to$ \rBestSCF{} RUA $\to$ \dMaxVampSCF{}--\eVampSCF{} depth-assisted CUA.} Zero-shot VLAs stay at 0/52 \texttt{StrictCF} even with native Panda-Hand \texttt{$\pi_{0.5}$-LIBERO} (1/52 desk grasp, 0/48 enclosed); open-weight \texttt{Fast-RUA} reaches \rBestSCF{} (\rBestSCFCnt{}/52) on both 4B and 9B \texttt{+VAMP} variants; and screenshot-and-click CUAs reproduce the same affordance split across two independent model families---0.0\%--\eBasicSCF{} (0/22 shelves) under raw Cartesian clicks (\texttt{E1}), rising under \texttt{E2} to \eFfVampSCF{}--\eVampSCF{} (4--6/22 shelves) on \texttt{gpt-6.3-astra} and \dMaxVampSCF{} (\dMaxVampShelfCnt{}/22 shelves, uncapped \texttt{max}) on \texttt{DeepSeek-V4.1-Flash-1214}.
\end{itemize}
Beyond establishing current SOTA baselines, we synthesize what these six complementary failure profiles imply for planning, grasping, perception, zero-shot foundation models, and VLA deployment in Section~\ref{sec:synthesis}.

\section{Audit Methodology and Evaluated Frontier}

\subsection{Calibrated Measurement Instrument (\texttt{FetchBench++})}
\label{sec:instrument}
We preserve the exact 13 public \texttt{*\_0} procedural scenes and 4 tasks per scene from \citet{han2024fetchbench} (asset commit \texttt{2ed02606}), totaling \textbf{52 fixed tasks}: 4 \emph{On Table}, 8 \emph{In Drawer}, 22 \emph{On Shelf}, and 18 \emph{In Basket}.
We port the convex-decomposed scene and object meshes, Franka Research~3 (FR3) kinematics and legacy \texttt{collision\_cvx} planner hulls, and the 35\,N steady-state finger clamp force ($700 \times 0.05$) to MuJoCo~4.1.0~\citep{todorov2012mujoco}.
As an explicit scope boundary, MuJoCo's elliptic contact solver and box finger pads may still differ in micro-slip dynamics from Isaac~Gym PhysX.
Pre-motion settling checks across all 3,848 primary rollouts (\fbTotalRuns{} runs $\times$ 52 tasks, plus 16 additional VLA diagnostic episodes; 28 total in Table~\ref{tab:vla_diag}) confirm \textbf{0/52 settling drops}: maximum pre-motion target drift stays $\Delta z \le 1.86\,$mm across all \fbTotalRuns{} runs ($0.31\,$mm across 63/64 open-source runs and $0.28\,$mm across all ten Track~E runs, well below the $30\,$mm drop threshold).
All tables therefore report the full 52-task denominator, while the public leaderboard JSON retains legacy \texttt{/50} and \texttt{/48} reference masks for backwards comparison with \citet{han2024fetchbench}.
Across all 57 open-loop runs on exclusive RTX~4090 hosts (54 with Ryzen~9~7950X and 3 GraspNet-1Billion Track~B runs with EPYC~7B13), median per-task total planning latency spans 0.20--2.85\,s in Track~A and 0.82--4.05\,s across Tracks~B and C1, and 8-worker MuJoCo execution finishes each 52-task suite in minutes.
As a cross-engine calibration anchor (acknowledging distinct physics engines, public 52-task vs.\ full test splits, and planner IK budgets instead of direct equivalence), classical \texttt{OMPL RRT-Connect} and \texttt{BIT*} reach 50.0\%--65.4\% Original Protocol on \texttt{Exact-Mesh} and 38.5\%--48.1\% on point clouds, matching the empirical difficulty band reported by \citet{han2024fetchbench} in Isaac~Gym (Table~3: 52.9\% \texttt{GA-Mesh-RRTConnect}, 30.6\% \texttt{GA-Ptd-RRTConnect}).

Following \citet{han2024fetchbench}, a task passes \textbf{Fetch} ($z \wedge x$) when lifted to $z \ge 0.28\,$m and withdrawn to $x \le 0.15\,$m, and passes \textbf{Original Protocol} ($z \wedge x \wedge e$) when every non-target distractor moves $< 0.10\,$m.
Every episode is audited by a C++17 FCL~0.7~\citep{pan2012fcl} \texttt{ExactMeshAuditor} against exact triangle meshes (static fixtures, distractors, FR3 self-collision pairs, and the carried target mesh rigidly attached to \texttt{panda\_hand} during retrieval) as the hard geometric collision gate, while recording FR3 joint-limit excursions separately as a kinematic diagnostic:
\begin{equation}
  \text{\texttt{StrictCF}} \;=\; (z \wedge x \wedge e) \;\wedge\; \text{approach\_e} \;\wedge\; \neg\text{app\_gt\_mesh\_col} \;\wedge\; \neg\text{ret\_gt\_mesh\_col}.
\end{equation}
Across 72 of 74 primary runs (all 57 Tier-1 open-loop runs, native Panda-Hand \texttt{$\pi_{0.5}$-LIBERO}, all four Track~D Fast-RUA runs, and all ten Track~E CUA runs), \texttt{ExactMeshAuditor} uses SHA-256-locked 24-piece CoACD concave decompositions for each FR3 link (\texttt{collision\_coacd/*.obj}).
These link meshes are clipped to official Apache-2.0 \texttt{visual/*.dae} geometry ($\le 0.001$\,mm max underfill, zero outward bloat beyond the link convex hull), removing up to $44.3$\,mm of single-hull shrink-wrap inflation on \texttt{link5}.
Only the two earlier zero-grasp DROID VLA runs used live \texttt{v2.0.0} single-hull FR3 meshes, and their 0/52 Fetch rate strictly bounds their \texttt{StrictCF} at 0.0\% under any mesh resolution.
Planners (including \texttt{OMPL} on \texttt{Exact-Mesh}) and MuJoCo physics retain upstream \texttt{collision\_cvx} geometry while \texttt{ExactMeshAuditor} audits trajectories against concave \texttt{collision\_coacd} meshes.
Occasional residual contacts on classical exact-mesh planners therefore arise from inter-waypoint discretization ($0.015\,$rad) or millimeter-scale differences between the legacy convex hull and true link geometry (e.g., a $1.8\,$mm \texttt{panda\_link6} graze on \texttt{M2T2 Exact-Mesh}).
Every task maps into one of seven mutually exclusive buckets (sum $= 52$): \texttt{success}, \texttt{start\_invalid}, \texttt{approach\_\allowbreak plan\_fail}, \texttt{approach\_\allowbreak collision}, \texttt{retrieval\_\allowbreak collision}, \texttt{retrieval\_\allowbreak plan\_fail}, and \texttt{physical\_\allowbreak grasp\_slip}.

\paragraph{Open-loop vs.\ closed-loop boundaries, sensor-rig asymmetry, and statistical granularity.}
Three measurement conventions bound cross-track comparisons.
First, \emph{open-loop and closed-loop \texttt{StrictCF} audit distinct trajectory scopes}.
In open-loop Tracks~A, B, and C1, FCL audits time-parameterized planned commands (\texttt{cmds\_app}/\texttt{cmds\_ret}), excluding the fixed $+42\,$mm linear grasp insertion and $+20\,$mm vertical lift governed by physical disturbance $e$.
In closed-loop Tracks~C2, D, and E, FCL audits every executed 60\,Hz \texttt{qpos} frame end-to-end (including insertion and lift), excluding only finger--target contact before stable grasp, attaching the carried target mesh rigidly at the measured hand-relative pose after grasp, and separating obstacle contacts from soft joint-limit excursions.
Collision-free non-grasping misses map to \texttt{approach\_plan\_fail} (C2/D) or \texttt{physical\_grasp\_slip} (E after motion begins), and Track~E timeouts score strictly as failures.

Second, \emph{sensor rigs follow each paradigm's native pretrained interface instead of forcing one camera count}.
\texttt{Exact-Mesh} and \texttt{Full-PC} provide oracle 360$^\circ$ geometry.
Realistic open-loop \texttt{Partial-PC} (Tracks~A, B, and C1) follows \citet{han2024fetchbench} with a static one-shot observation from two calibrated fixed third-person RGB-D cameras (\texttt{cam\_left}, \texttt{cam\_right}) plus target instance masks and \emph{no} wrist camera---providing fused depth clouds to 3D point-cloud methods and paired camera-frame RGB-D/depth views to GraspNet-1Billion detectors.
By contrast, closed-loop VLAs (Track~C2) consume one third-person exterior RGB plus one eye-in-hand wrist RGB without depth or target masks.
Closed-loop RUAs (Track~D) consume calibrated exterior (\texttt{cam\_iso\_left}) plus wrist RGB-D for VLM/HSV localization (no ground-truth masks), while \texttt{+VAMP} builds its obstacle cloud from \texttt{cam\_left}/\texttt{cam\_right} depth.
Track~E CUAs receive only a $1440\times 840$ browser screenshot showing \texttt{cam\_iso\_left} + wrist RGB and GUI readouts (no raw depth, code tools, or GT masks to the model); in \texttt{E2}, the backend controller internally drives \texttt{VAMP} from calibrated dual-view depth, a rendered robot mask, and a red-pixel carried-object heuristic.

Third, \emph{statistical granularity}: with $n = 52$ fixed tasks ($1\text{ task} = 1.92\,$pp; \emph{On Table} $n=4$, \emph{In Drawer} $n=8$) evaluated under single-seed runs across all \fbTotalRuns{} configurations, 1--2 task margins lie within single-seed stochastic variance (from RRT sampling, diffusion grasping, and GPU trajectory seeds).
We therefore emphasize structural gaps ($\ge 5$ tasks / $\ge 10\,$pp) and treat 1--2 task leads as statistically tied.

\subsection{Six-Paradigm Track Matrix and Hardware Parity}
\label{sec:matrix}
Across the 57 Tier-1 open-loop \texttt{v2.1.0} runs, 54 executed on a single exclusive \fbGpuModel{} GPU (24\,GB VRAM) with an \fbOpenCpuModel{} CPU (\fbOpenCpuThreads{} threads, \fbOpenRamGb{}\,GB RAM), and the 3 camera-frame GraspNet-1Billion Track~B runs ran on an exclusive \fbGpuModel{} GPU with an \fbGnCpuModel{} CPU (\fbGnCpuThreads{} threads, \fbGnRamGb{}\,GB RAM).
All 7 open-source closed-loop VLA/RUA runs also executed on exclusive \fbGpuModel{} hosts: DROID VLAs on \fbClosedCpuModel{} (\fbClosedCpuThreads{} threads, \fbClosedRamGb{}\,GB RAM), \texttt{$\pi_{0.5}$-LIBERO} on AMD EPYC~75F3 (128 threads, 504\,GB RAM), and all four \texttt{v2.1.0} Fast-RUA runs on AMD EPYC~7532 (64 threads, 504\,GB RAM, archiving all 208 60\,Hz trajectories).
The \fbTrackERuns{} unsigned local Track~E CUA runs executed MuJoCo~3.10.0 CPU simulation, EGL rendering, Playwright Chrome, and CPU \texttt{VAMP} on a local Intel Core i9-14900KF host under identical \texttt{v2.1.0} 24-piece CoACD auditing across two cloud model families: (a)~\texttt{gpt-6.3-astra} (\texttt{low} reasoning, 300\,s cap) via direct Codex JSON CLI (unpatched VAMP) and streaming Freefall (\texttt{walidboulanouar/freefall @ d61d944c}, FR3-patched 7-joint VAMP on \texttt{E2}); and (b)~rolling alias \texttt{deepseek-flash} (\texttt{DeepSeek-V4.1-Flash-1214}, FR3-patched VAMP on \texttt{E2}) via direct JSON API (\texttt{low}, 300\,s cap), native CUA tool (\texttt{max} reasoning, full multi-turn history, no wall cap), and streaming Freefall with thinking disabled (no wall cap).
Independent offline trajectory rechecks across all 520 Track~E episodes (\eAllRecheckStates{} states across all five batches) confirmed \textbf{0 changed outcome flags}.

Every baseline is evaluated strictly off-the-shelf---pinned to exact Git commit SHAs across all 14 open-source codebases, with zero FetchBench-specific fine-tuning, retraining, or RL post-training.
Full per-adapter parameters and fairness disclosures are consolidated in Appendix~\ref{app:provenance} (Tables~\ref{tab:provenance} and~\ref{tab:adapters}).
Open-loop Tracks~A, B, and C1 enforce a 60\,s per-task planning budget (scene build, grasp/IK, and planning, excluding MuJoCo rollout) with zero scene caching across \texttt{Exact-Mesh}, \texttt{Full-PC} (360$^\circ$ cloud), and \texttt{Partial-PC} (dual-camera EGL depth + segmentation, zero GT mesh/pose access):
\begin{itemize}
  \item \textbf{Track~A (Motion Planning, GT GA grasps; 24 runs):} C++ OMPL \texttt{RRT-Connect}~\citep{sucan2012ompl,kuffner2000rrtconnect} and \texttt{BIT*}~\citep{gammell2020bitstar}; SIMD \texttt{VAMP RRT-Connect}~\citep{thomason2024vamp} and \texttt{FCIT*}~\citep{wilson2025fcit} (precompiled Panda bounds and voxelized surface clouds); GPU \texttt{cuRoboV2-Fast}~\citep{sundaralingam2023curobo} contrasting NVIDIA's default 61-sphere FR3 model against \texttt{fetchbench-protocol}'s conservative 1,451-sphere model; and neural planners \texttt{Neural MP}~\citep{dalal2025neuralmp} and \texttt{M$\pi$Nets}~\citep{fishman2022mpinets} in an isolated \texttt{fishbotics/\allowbreak pointnet2\_ops@v3.2.0} environment.
  \item \textbf{Track~B (Grasp Planning, locked OMPL RRT-Connect, cap 200; 18 runs):} Five three-modality generators---scene-conditioned \texttt{EdgeGraspNet} and \texttt{VN-EdgeGraspNet}~\citep{huang2023edgegraspnet}, \texttt{M2T2}~\citep{yuan2023m2t2}, \texttt{Contact-GraspNet}~\citep{sundermeyer2021contactgraspnet}, and object-only diffusion \texttt{GraspGen}~\citep{murali2026graspgen}---plus three camera-frame GraspNet-1Billion~\citep{fang2020graspnet} detectors evaluated natively on \texttt{Partial-PC} (\texttt{RNGNet}~\citep{chen2024rngnet}, \texttt{EconomicGrasp}~\citep{wu2024economicgrasp}, and \texttt{FineGrasp}~\citep{du2025finegrasp}) via the analytically verified GraspNet-1B-to-\texttt{panda\_hand} transform.
  \item \textbf{Track~C1 (Joint Modular Pipelines, zero GT grasps; 15 runs):} Cross-matrix pairing \texttt{GraspGen}, \texttt{EdgeGraspNet}, and \texttt{M2T2} with \texttt{VAMP RRT-Connect} and \texttt{cuRoboV2-Fast (1451-sph)}.
  \item \textbf{Track~C2 (Closed-Loop VLAs, \texttt{closed-loop-rgb}; 3 runs + 28-episode diagnostic):} DROID-pretrained~\citep{khazatsky2024droid} \texttt{$\pi_{0.5}$-DROID}~\citep{black2025pi05} and \texttt{$\pi_0$-FAST-DROID}~\citep{pertsch2025fast} alongside native MuJoCo Franka Panda-Hand \texttt{$\pi_{0.5}$-LIBERO}~\citep{black2025pi05,liu2023libero} via \texttt{openpi}, evaluated strictly zero-shot for off-the-shelf parity, plus a 28-episode open-desk diagnostic on \texttt{RigidObjDesk\_0} (Table~\ref{tab:vla_diag}).
  \item \textbf{Track~D (Agentic RUAs, \texttt{closed-loop-rgbd}; 4 runs):} SFT-only 4B and 9B checkpoints of \texttt{Fast-RUA}~\citep{guo2026fastrua} via vLLM with observation-derived HSV RGB-D \texttt{find}/\texttt{measure} tools (zero GT leak), ablated across Cartesian \texttt{Native IK} vs.\ observed-depth 7-DoF \texttt{+VAMP} (macro moves $>8\,$cm via VAMP, terminal $\le 8\,$cm insertion or fallback via Cartesian IK).
  \item \textbf{Track~E (Computer-Use Agents, screenshot-and-click GUI console; 10 paired runs across 2 models):} Cloud \texttt{gpt-6.3-astra} (2 clients, 300\,s cap) and \texttt{DeepSeek-V4.1-Flash-1214} (3 reasoning/client harnesses, 300\,s cap and uncapped) operating an offscreen $1440\times 840$ Playwright console solely via pixel left-clicks (zero shell/code/depth/DOM/RPC access; 32-turn / 1,050-tick cap). Within every paired batch, \textbf{E1 (\texttt{gui-basic})} provides damped Cartesian IK steps and gripper toggles, while \textbf{E2 (\texttt{gui-vamp})} adds pixel-selected calibrated-depth \texttt{top}/\texttt{front} pregrasps, lateral alignment, red-pixel carried-object estimation, and observed-depth \texttt{VAMP} (unpatched Panda bounds in Codex CLI; FR3 bounds in Freefall and all DeepSeek batches; no 6-DoF grasp generator; E2 vs.\ E1 measures this bundled assistance package rather than \texttt{VAMP} alone).
\end{itemize}

\section{2026 Six-Paradigm SOTA Audit}

\subsection{Headline SOTA Scorecard and the Exact-Mesh Audit Gap}
\begin{table}[tb]
\centering
\caption{2026 six-paradigm SOTA scorecard on FetchBench++ (\texttt{fetchbench-protocol v2.1.0}, 52 fixed tasks, MuJoCo 35\,N, 0/52 settling drops; 64 open-source RTX~4090 runs across Tracks~A--D plus 10 unsigned local Track~E runs across \texttt{gpt-6.3-astra} and \texttt{DeepSeek-V4.1-Flash-1214}). Under realistic partial observation, every open-loop paradigm exhibits a large gap between Original Protocol ($z\wedge x\wedge e$) and exact-mesh \texttt{StrictCF}.}
\label{tab:five_paradigms}
\footnotesize
\setlength{\tabcolsep}{2.5pt}
\begin{tabular}{@{}lll rrrrr@{}}
\toprule
Track & Input & Leading System & Orig.\ (\%) & SCF (\%) & $\Delta_{\text{audit}}$ & Col (A/R) & Plan/Ep.\ (s) \\
\midrule
A (Motion, GT GA) & Exact-Mesh & OMPL RRT-Connect & 65.4 & \textbf{63.5} & $-$1.9 & 0/1 & 1.12 \\
A (Motion, GT GA) & Partial-PC & Neural MP (TTO)$^{\P}$ & 53.8 & \textbf{30.8} & $-$23.1 & 12/31 & 2.18 \\
B (Grasp, OMPL) & Exact-Mesh & VN-EdgeGraspNet & 50.0 & \textbf{48.1} & $-$1.9 & 1/3 & 1.19 \\
B (Grasp, OMPL) & Partial-PC & VN-EdgeGraspNet$^{\S}$ & 36.5 & \textbf{17.3} & $-$19.2 & 3/17 & 1.59 \\
C1 (Joint Modular) & Exact-Mesh & EdgeGrasp + cuRobo-1451 & 30.8 & \textbf{28.8} & $-$1.9 & 0/3 & 0.94 \\
C1 (Joint Modular) & Partial-PC & GraspGen + VAMP & 34.6 & \textbf{21.2} & $-$13.5 & 1/18 & 1.03 \\
C2 (Closed-Loop VLA) & Dual RGB & $\pi_{0.5}$-LIBERO$^{\ddagger}$ & 0.0 & 0.0 & 0.0 & 11/1 & 10.3$^{\dagger}$ \\
D (Agentic RUA) & RGB-D + Code & Fast-RUA-4B + VAMP$^{\parallel}$ & 17.3 & \textbf{15.4} & $-$1.9 & 27/3 & 25.0$^{\dagger}$ \\
E (Computer-Use) & GUI + VAMP & \texttt{gpt-6.3-astra} (Codex E2)$^{\diamond}$ & 34.6 & \textbf{25.0} & $-$9.6 & 18/17 & 300.0$^{\star}$ \\
\bottomrule
\end{tabular}
\vspace{2pt}
\parbox{\linewidth}{\scriptsize\textit{Notes:} Single-seed runs ($1/52 = 1.92$\,pp); 1--2 task margins lie within single-seed granularity. Open-loop Tier-1 runs (54 on Ryzen~9~7950X, 3 GraspNet-1B on EPYC~7B13, all RTX~4090), $\pi_{0.5}$-LIBERO, Track~D Fast-RUA, and Track~E are audited under \texttt{v2.1.0} 24-piece CoACD FR3 meshes (the two 0\%-grasp DROID VLAs used live \texttt{v2.0.0} single-hull meshes). Open-loop Plan/Ep.\ (s) reports median planning latency; $^{\dagger}$closed-loop (C2/D) reports median full-episode time. $^{\P}$Within 1--2 tasks of \texttt{OMPL} (28.8\%) and \texttt{VAMP} (26.9\%). $^{\S}$Tied at 17.3\% (9/52) \texttt{StrictCF} with \texttt{EdgeGraspNet} (broken by higher Orig.). $^{\ddagger}$Native Panda-Hand $\pi_{0.5}$-LIBERO (1/52 grasp, 11/1 col.) tied at 0.0\% \texttt{StrictCF} with DROID VLAs. $^{\parallel}$Tied at 15.4\% (8/52) \texttt{StrictCF} with \texttt{Fast-RUA-9B + VAMP} (0 dirty fetches, 22/2 col., 0/0 soft joint-limit excursions, 23.8\,s; broken by higher Orig.). $^{\diamond}$Cloud CUA (\texttt{gpt-6.3-astra}, unsigned local MuJoCo~3.10.0 CPU study, offline-rechecked with 0 changed flags; Freefall E2 scores 42.3\% Orig.\ / 13.5\% \texttt{StrictCF} in 256.1\,s, and uncapped \texttt{DeepSeek-V4.1-Flash max E2} scores 19.2\% Orig.\ / 9.6\% \texttt{StrictCF} in 912.2\,s, Table~\ref{tab:closed_loop}); $^{\star}$300\,s wall cap (Codex E2: 30/52 timeouts, 203.8\,s median on 13 \texttt{StrictCF} passes).}
\end{table}

\begin{figure}[tb]
  \centering
  \includegraphics[width=\linewidth]{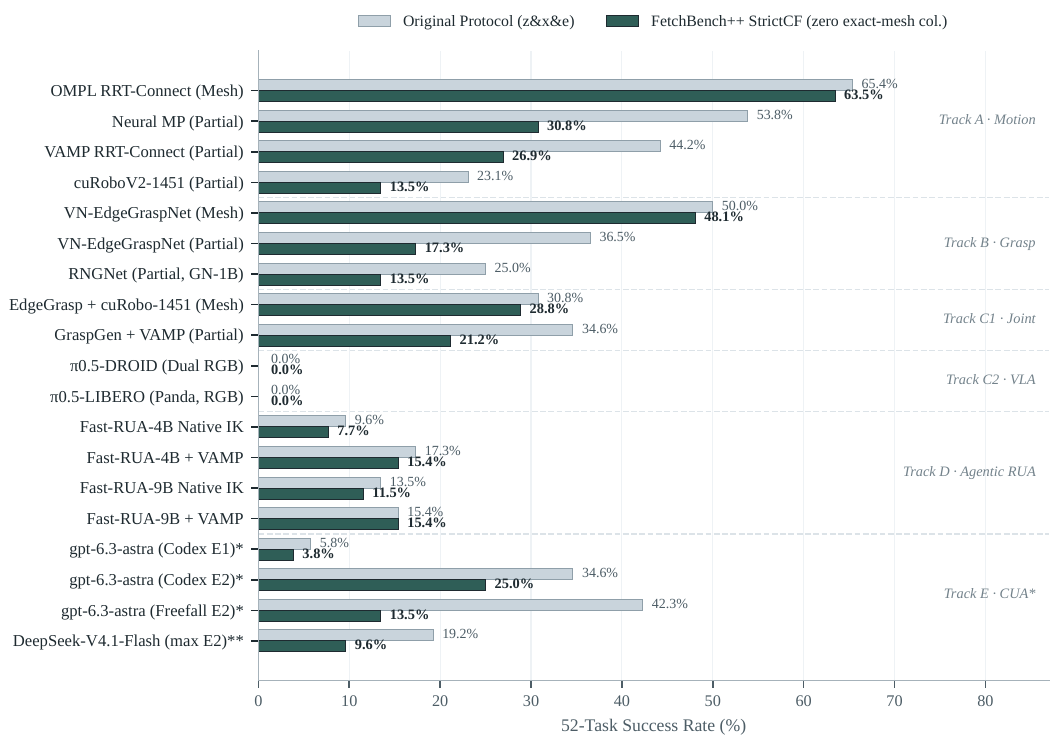}
  \caption{2026 six-paradigm SOTA landscape on FetchBench++ (\texttt{v2.1.0}, 52 fixed tasks, MuJoCo 35\,N, 0/52 settling drops). Comparing Original Protocol ($z \wedge x \wedge e$, slate) against exact-mesh \texttt{StrictCF} (teal) exposes 13.5--23.1\,pp of hidden collisions across open-loop \texttt{Partial-PC} leaders, 28.8\,pp on streaming \texttt{Freefall E2}, and 9.6\,pp on \texttt{DeepSeek-V4.1-Flash (max E2)}, alongside the jump from raw GUI clicking (\texttt{E1}) to depth-assisted \texttt{VAMP} console control (\texttt{E2}). $^{\ast}$Cloud CUA in unsigned local studies under a 300\,s cap; $^{\ast\ast}$uncapped wall budget (912.2\,s median, Table~\ref{tab:trackE_deepseek}).}
  \label{fig:landscape}
\end{figure}

Table~\ref{tab:five_paradigms} and Figure~\ref{fig:landscape} anchor the 2026 SOTA coordinates across all six paradigms.
Three headline results stand out.
First, \textbf{open-source realistic end-to-end retrieval remains capped at \cGgVampPartSCF{} (\cGgVampPartSCFCnt{}/52)}: with zero ground-truth grasps under dual-camera \texttt{Partial-PC}, the leading open-source modular pipeline (\texttt{GraspGen + VAMP RRT-Connect}, \cGgVampPartWall{}\,s) leaves nearly four-fifths of cluttered retrieval tasks unsolved strictly collision-free---42.3\,pp below oracle-grasp exact-mesh SOTA (\mOmplMeshSCF{}).
Second, \textbf{a frontier screenshot-and-click CUA with depth-assisted console tools spans \eFfVampSCF{}--\eVampSCF{} (7--13/52) across two harnesses at 200$\times$ higher latency}: proprietary \texttt{gpt-6.3-astra} peaks at \eVampSCF{} (\eVampSCFCnt{}/52) under direct Codex CLI (\texttt{E2}) and reaches \eFfVampOff{} Original / \eFfVampSCF{} \texttt{StrictCF} under the faster streaming Freefall client (\eFfVampWall{}\,s median, \eFfVampPassMed{}\,s on solved tasks)---within single-seed granularity of \texttt{GraspGen + VAMP} (\cGgVampPartSCF{}) while requiring a 300\,s interactive budget vs.\ \cGgVampPartWall{}\,s local planning.
Third, \textbf{displacement-only metrics substantially inflate SOTA under partial observation}: enforcing exact triangle-mesh auditing drops every \texttt{Partial-PC} open-loop leader by 13.5--23.1\,pp (up to 26.9\,pp on \texttt{Neural MP Full-PC}) and drops \texttt{gpt-6.3-astra (Freefall E2)} by \textbf{28.8\,pp} (\eFfVampOff{} $\to$ \eFfVampSCF{}, \eFfVampDirty{}/22 dirty fetches).
Note that open-loop \emph{Plan/Ep.} times in Table~\ref{tab:five_paradigms} measure local planning latency alone (0.94--2.18\,s), whereas closed-loop times ($10.3^{\dagger}$--$25.0^{\dagger}$\,s in C2/D; $300.0^{\star}$\,s cap in E) include full rendered 60\,Hz episodes and multi-turn model inference and should not be compared directly as raw inference speed.

\subsection{Motion Planning SOTA (Track A)}
\begin{table}[tb]
\centering
\caption{Track~A (Motion Planning with frozen ground-truth GA grasps) across all 8 planners and 3 observation modalities on a single exclusive Ryzen~9~7950X + RTX~4090 host (\texttt{v2.1.0}).}
\label{tab:trackA}
\footnotesize
\setlength{\tabcolsep}{3.6pt}
\begin{tabular}{@{}ll rrrr rrrr rrrr@{}}
\toprule
 & & \multicolumn{4}{c}{\textbf{Exact-Mesh}} & \multicolumn{4}{c}{\textbf{Full-PC}} & \multicolumn{4}{c}{\textbf{Partial-PC}} \\
\cmidrule(lr){3-6}\cmidrule(lr){7-10}\cmidrule(lr){11-14}
Method & Family & Orig. & SCF & Col & $t$(s) & Orig. & SCF & Col & $t$(s) & Orig. & SCF & Col & $t$(s) \\
\midrule
OMPL RRT-Connect & Classical & \textbf{65.4} & \textbf{63.5} & 0/1 & 1.12 & \underline{48.1} & \textbf{32.7} & 9/10 & 2.46 & \underline{48.1} & \underline{28.8} & 6/14 & 1.45 \\
OMPL BIT* & Classical & \underline{50.0} & \underline{50.0} & 0/1 & 2.07 & 38.5 & \underline{30.8} & 7/4 & 2.85 & 44.2 & \underline{28.8} & 4/10 & 2.19 \\
VAMP RRT-Connect & SIMD & 40.4 & 32.7 & 9/6 & 1.32 & 38.5 & \textbf{32.7} & 9/6 & 0.90 & 44.2 & 26.9 & 8/19 & 0.91 \\
VAMP FCIT* & SIMD & 42.3 & 40.4 & 6/1 & 1.31 & 34.6 & 28.8 & 10/3 & 0.92 & \underline{48.1} & 26.9 & 9/19 & \underline{0.83} \\
cuRoboV2 (1451-sph) & GPU Opt & 30.8 & 30.8 & 0/0 & \underline{0.85} & 28.8 & 26.9 & 1/4 & \underline{0.84} & 23.1 & 13.5 & 2/15 & 1.03 \\
cuRoboV2 (61-sph) & GPU Opt & 40.4 & 26.9 & 9/7 & \textbf{0.23} & 42.3 & 17.3 & 11/11 & \textbf{0.20} & 40.4 & 23.1 & 8/23 & \textbf{0.26} \\
Neural MP (TTO) & Neural & \underline{50.0} & 25.0 & 20/35 & 2.00 & \textbf{59.6} & \textbf{32.7} & 21/31 & 1.97 & \textbf{53.8} & \textbf{30.8} & 12/31 & 2.18 \\
M$\pi$Nets & Neural & 0.0 & 0.0 & 3/0 & 2.31 & 0.0 & 0.0 & 4/0 & 2.30 & 0.0 & 0.0 & 4/0 & 2.37 \\
\bottomrule
\end{tabular}
\vspace{2pt}
\parbox{\linewidth}{\scriptsize\textit{Notes:} All rates use the full 52-task denominator (0/52 settling drops; $1/52 = 1.92$\,pp; single-seed runs). Orig.\ = Original FetchBench ($z\wedge x\wedge e$, \%); SCF = \texttt{StrictCF} zero-collision success (\%); Col = exact triangle-mesh collision counts on planned commands (App/Ret out of 52); $t$(s) = median per-task total planning wall time (scene build, grasp/IK, and planning, excluding MuJoCo stepping) on a single exclusive Ryzen~9~7950X + RTX~4090 host. \textbf{Bold} / \underline{underline} mark 1st / 2nd distinct values per column.}
\end{table}

\begin{figure}[tb]
  \centering
  \includegraphics[width=\linewidth]{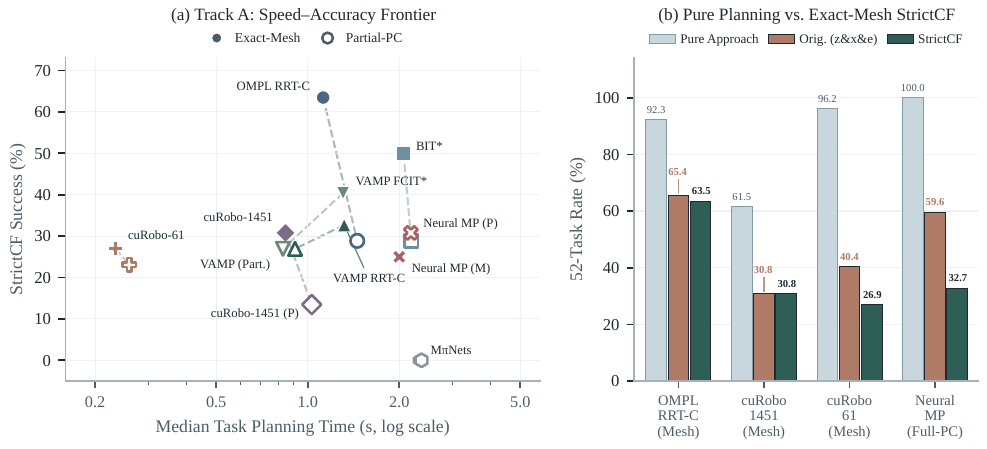}
  \caption{Track~A motion planning audit (\texttt{v2.1.0}). (a)~Speed--accuracy Pareto frontier across \texttt{Exact-Mesh} (filled) and \texttt{Partial-PC} (hollow, dashed connectors); \texttt{OMPL RRT-Connect} leads \texttt{Exact-Mesh} (\mOmplMeshSCF{}) while \texttt{cuRobo-61} (\mCuroboLoMeshWall{}--\mCuroboLoPartWall{}\,s) and \texttt{VAMP} (\mFcitPartWall{}--\mVampPartWall{}\,s) dominate latency. (b)~Pure approach rate vs.\ Original ($z \wedge x \wedge e$) and \texttt{StrictCF}, contrasting exact-mesh checking against coarse-sphere and neural collision gaps.}
  \label{fig:trackA}
\end{figure}

Given oracle ground-truth grasps (Table~\ref{tab:trackA}, Figure~\ref{fig:trackA}), planning performance splits cleanly between exact geometry and point-cloud perception:
\begin{itemize}
  \item \textbf{Exact-mesh SOTA belongs to classical FCL search, and patching \texttt{VAMP} to FR3 limits leaves Track~A \texttt{StrictCF} net-invariant.} On \texttt{Exact-Mesh}, C++ \texttt{OMPL RRT-Connect} achieves \textbf{\mOmplMeshSCF{}} (\mOmplMeshSCFCnt{}/52) \texttt{StrictCF} in \mOmplMeshWall{}\,s with only \mOmplMeshColA{}/\mOmplMeshColR{} residual exact-mesh collisions, outpacing asymptotically optimal \texttt{OMPL BIT*} (\mBitMeshSCF{}, \mBitMeshColA{}/\mBitMeshColR{} col.) by 13.5\,pp and SIMD \texttt{VAMP FCIT*} / \texttt{RRT-Connect} (\mFcitMeshSCF{} / \mVampMeshSCF{}) by 23.1--30.8\,pp because bidirectional exact-mesh checking navigates narrow shelf and basket apertures without 10\,mm voxel inflation or coarse sphere approximations. To test whether Panda's narrower joint bounds ($q_6 \le 3.7525\,$rad vs.\ FR3 $4.5169\,$rad) explain \texttt{VAMP}'s Track~A ceiling, we ran a separate same-host A/B regression on the local i9-14900KF host patching all 7 adapter bounds to FR3 while retaining \texttt{VAMP}'s Panda sampler and collision spheres (Table~\ref{tab:trackE_diag}). Relative to this fresh local baseline (which sits within 1--2 tasks of Table~\ref{tab:trackA}'s RTX~4090 run due to RRT sampling variance), patching shifts Original Protocol modestly (21$\to$22 \texttt{Exact-Mesh}, 24$\to$25 \texttt{Full-PC}, 23$\to$23 \texttt{Partial-PC}; Fetch 23$\to$24) yet leaves \texttt{StrictCF} \textbf{net-invariant} across all three regimes (18$\to$18, 15$\to$15, 16$\to$16 via balanced $\pm 1$, $\pm 1$, and $\pm 3$ task swaps), confirming that voxelization and sphere geometry---not joint-limit truncation---govern \texttt{VAMP}'s Track~A ceiling.
  \item \textbf{Point-cloud observation compresses all leading planners into a tight 26.9\%--32.7\% band.} On \texttt{Full-PC}, \texttt{OMPL RRT-Connect} (\mOmplFullWall{}\,s), \texttt{VAMP RRT-Connect} (\mVampFullWall{}\,s, 2.7$\times$ faster), and \texttt{Neural MP} (\mNmpFullWall{}\,s) tie exactly at \mVampFullSCF{} (17/52) \texttt{StrictCF}. On \texttt{Partial-PC}, \texttt{Neural MP} (\mNmpPartSCF{}, 16/52), \texttt{OMPL RRT-Connect}/\texttt{BIT*} (\mOmplPartSCF{}, 15/52), and \texttt{VAMP RRT-Connect}/\texttt{FCIT*} (\mVampPartSCF{}, 14/52) all cluster within 1--2 tasks (statistically tied), with SIMD \texttt{VAMP} delivering 1.6--2.6$\times$ lower wall time (\mFcitPartWall{}--\mVampPartWall{}\,s) and \texttt{cuRoboV2-Fast (61-sph)} achieving the fastest planning overall (\mCuroboLoFullWall{}--\mCuroboLoPartWall{}\,s).
  \item \textbf{Sphere resolution trades safety against narrow-passage clearance.} Moving \texttt{cuRoboV2-Fast} from 61 spheres to the conservative 1,451-sphere FR3 model achieves \textbf{exact \mCuroboHiMeshColA{}/\mCuroboHiMeshColR{} GT collisions on \texttt{Exact-Mesh}} and lifts \texttt{StrictCF} on \texttt{Exact-Mesh} (\mCuroboLoMeshSCF{} $\to$ \mCuroboHiMeshSCF{}) and \texttt{Full-PC} (\mCuroboLoFullSCF{} $\to$ \mCuroboHiFullSCF{}), while stricter inflation lowers \texttt{Partial-PC} recall (\mCuroboLoPartSCF{} vs.\ \mCuroboHiPartSCF{}).
  \item \textbf{Neural motion planning: competitive point-cloud recall, severe collision gap, 0/18 on baskets, and dependency fragility.} Properly isolated with upstream \texttt{fishbotics/\allowbreak pointnet2\_ops@v3.2.0}, \texttt{Neural MP} attains the highest Original Protocol scores on \texttt{Full-PC} (\mNmpFullOff{}) and \texttt{Partial-PC} (\mNmpPartOff{}) and competitive \texttt{StrictCF} (\mNmpFullSCF{} / \mNmpPartSCF{}). Because \texttt{Neural MP} lacks a native mesh encoder and consumes sampled surface clouds under stochastic 64-rollout TTO, its \texttt{Exact-Mesh} score (\mNmpMeshSCF{}) trails its own \texttt{Full-PC} and \texttt{Partial-PC} runs by 5.8--7.7\,pp, reflecting both surface-sampling shifts and denser nearby obstacle points under its 2\,cm proximity ranking. Exact triangle-mesh auditing exposes two structural weaknesses: (i)~a \textbf{23.1--26.9\,pp audit gap} (\mNmpFullColA{}/\mNmpFullColR{} collisions on \texttt{Full-PC}, \mNmpPartColA{}/\mNmpPartColR{} on \texttt{Partial-PC}) because TTO ranks rollouts by cloud proximity without hard rejection; and (ii)~\textbf{0/18 (0.0\%) \texttt{StrictCF} on \emph{In Basket}} across all three modalities, failing to clear high container rims during extraction. Meanwhile, \texttt{M$\pi$Nets} scores \mMpiMeshSCF{} (17.3\%--19.2\% approach, 0\% retrieval) despite verified \textbf{14/15 (93.3\%)} success on its own Zenodo tabletop benchmark, reflecting absent in-hand carried-object training and shelf/basket domain shift. Running either network against standard \texttt{pointnet2\_ops} (which uses \texttt{ReLU} and omits \texttt{grouped\_xyz /= radius}, creating a 20$\times$ Layer-1 shift) silently collapses \texttt{M$\pi$Nets} from 93.3\% to 0.0\% and \texttt{Neural MP} from 32.7\% to 1.9\%--7.7\% without raising runtime errors---a cautionary reproducibility lesson for cross-paradigm robotics benchmarks.
\end{itemize}

\subsection{6-DoF Grasp Generation SOTA (Track B)}
\begin{table}[tb]
\centering
\caption{Track~B (Grasp Planning with locked open-source C++ OMPL RRT-Connect, cap 200 ranked candidates) across 8 public 6-DoF grasp generators: 5 three-modality networks and 3 camera-frame GraspNet-1Billion detectors evaluated natively on \texttt{Partial-PC} (\texttt{v2.1.0}).}
\label{tab:trackB}
\footnotesize
\setlength{\tabcolsep}{3.5pt}
\begin{tabular}{@{}ll rrrr rrrr rrrr@{}}
\toprule
 & & \multicolumn{4}{c}{\textbf{Exact-Mesh}} & \multicolumn{4}{c}{\textbf{Full-PC}} & \multicolumn{4}{c}{\textbf{Partial-PC}} \\
\cmidrule(lr){3-6}\cmidrule(lr){7-10}\cmidrule(lr){11-14}
Method & Family & Orig. & SCF & Col & $t$(s) & Orig. & SCF & Col & $t$(s) & Orig. & SCF & Col & $t$(s) \\
\midrule
EdgeGraspNet & SE(3)-Local & \underline{44.2} & \underline{44.2} & 1/0 & 1.14 & 28.8 & 17.3 & 9/8 & 3.55 & \underline{32.7} & \textbf{17.3} & 6/13 & \textbf{1.55} \\
VN-EdgeGraspNet & SE(3)-VN & \textbf{50.0} & \textbf{48.1} & 1/3 & 1.19 & \underline{32.7} & \underline{25.0} & 7/7 & 3.98 & \textbf{36.5} & \textbf{17.3} & 3/17 & \underline{1.59} \\
M2T2 & Transformer & 40.4 & 38.5 & 0/2 & \textbf{1.08} & 26.9 & 23.1 & 3/2 & \underline{2.82} & 19.2 & 7.7 & 3/12 & 2.02 \\
Contact-GraspNet & PointNet++ & 40.4 & 40.4 & 0/0 & 1.30 & \textbf{34.6} & \underline{25.0} & 2/7 & \textbf{2.21} & 21.2 & 9.6 & 5/18 & 2.01 \\
GraspGen & Diffusion & 40.4 & 40.4 & 0/1 & \underline{1.13} & \underline{32.7} & \textbf{26.9} & 1/3 & 4.05 & 21.2 & 11.5 & 5/14 & 1.93 \\
\midrule
RNGNet$^{\ast}$ & GN1B RGB-D & --- & --- & --- & --- & --- & --- & --- & --- & 25.0 & \underline{13.5} & 10/21 & 2.45$^{\dagger}$ \\
EconomicGrasp$^{\ast}$ & GN1B-Mink & --- & --- & --- & --- & --- & --- & --- & --- & 25.0 & 9.6 & 7/24 & 2.44$^{\dagger}$ \\
FineGrasp$^{\ast}$ & GN1B-Mink & --- & --- & --- & --- & --- & --- & --- & --- & 17.3 & 7.7 & 9/22 & 2.51$^{\dagger}$ \\
\bottomrule
\end{tabular}
\vspace{2pt}
\parbox{\linewidth}{\scriptsize\textit{Notes:} All 18 runs use the full 52-task denominator (0/52 settling drops; $1/52 = 1.92$\,pp; single-seed runs) with locked C++ OMPL \texttt{RRT-Connect} (cap 200 ranked candidates). Top five 3-modality generators ran on Ryzen~9~7950X + RTX~4090; $^{\ast}$camera-frame GraspNet-1Billion detectors (\texttt{RNGNet}, \texttt{EconomicGrasp}, \texttt{FineGrasp}) are trained on single-view camera RGB-D/depth clouds and evaluated natively on \texttt{Partial-PC} only (dual calibrated \texttt{cam\_left}/\texttt{cam\_right} camera frames mapped analytically to \texttt{panda\_hand}; \texttt{Exact-Mesh}/\texttt{Full-PC} marked ``---'', not applicable). $^{\dagger}$Measured on an exclusive EPYC~7B13 + RTX~4090 host (not cross-host speed-ratioed against Ryzen~9~7950X rows). \textbf{Bold} / \underline{underline} mark 1st / 2nd distinct values per column (ranked across all 8 generators on \texttt{Partial-PC}).}
\end{table}

\begin{figure}[tb]
  \centering
  \includegraphics[width=\linewidth]{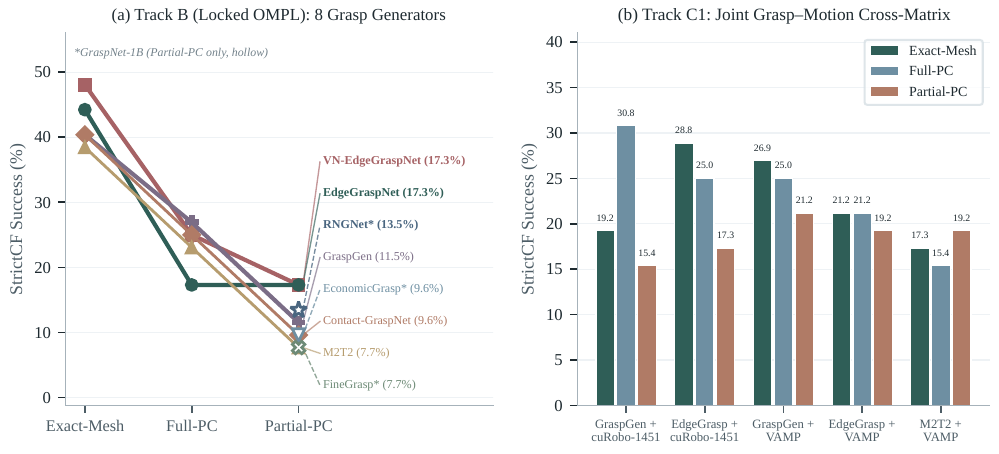}
  \caption{(a)~Track~B evaluation under locked \texttt{OMPL RRT-Connect} (\texttt{v2.1.0}): all five three-modality 6-DoF grasp generators drop 27--31\,pp from \texttt{Exact-Mesh} to \texttt{Partial-PC}, while three camera-frame GraspNet-1Billion detectors (hollow markers, \texttt{Partial-PC} only) span \bFinePartSCF{}--\bRngPartSCF{}. (b)~Track~C1 modular grasp--motion cross-matrix across all three observation regimes.}
  \label{fig:trackB}
\end{figure}

Isolating eight public 6-DoF grasp generators under locked C++ \texttt{OMPL RRT-Connect} (Table~\ref{tab:trackB}, Figure~\ref{fig:trackB}(a)) reveals uniform occlusion vulnerability alongside tabletop-to-enclosure transfer limits:
\begin{itemize}
  \item \textbf{Scene-conditioned $\mathrm{SE}(3)$ edge networks lead exact geometry and partial views.} On \texttt{Exact-Mesh}, \texttt{VN-EdgeGraspNet} reaches \textbf{\bVnMeshSCF{}} (\bVnMeshSCFCnt{}/52) and \texttt{EdgeGraspNet} reaches \bEdgeMeshSCF{} (\bEdgeMeshColA{}/\bEdgeMeshColR{} col.), ahead of \texttt{GraspGen} (\bGgMeshColA{}/\bGgMeshColR{} col.) and \texttt{Contact-GraspNet} (exact \bCgnMeshColA{}/\bCgnMeshColR{} collisions), both tied at \bGgMeshSCF{}, with \texttt{M2T2} one task behind at \bMttMeshSCF{} (\bMttMeshColA{}/\bMttMeshColR{} col.). Because \texttt{GraspGen} takes segmented object clouds alone without scene context, its candidates trigger lower exact-mesh approach recall (\bGgMeshApp{} vs.\ \bEdgeMeshApp{} for \texttt{EdgeGraspNet}), whereas on \texttt{Full-PC} \texttt{GraspGen} leads narrowly at \bGgFullSCF{} (14/52 vs.\ 13/52 for \texttt{VN-EdgeGraspNet} and \texttt{Contact-GraspNet}, within 1-task granularity).
  \item \textbf{All five three-modality generators lose 27--31\,pp under dual-camera partial observation.} With multi-view camera-oriented normals properly aligned across both cameras, \texttt{VN-EdgeGraspNet} (\bVnPartOff{} Orig.\ / \bVnPartSCF{} \texttt{StrictCF}) and \texttt{EdgeGraspNet} (\bEdgePartOff{} / \bEdgePartSCF{}) tie at the top of \texttt{Partial-PC} (9/52), followed among the three-modality models by \texttt{GraspGen} (\bGgPartSCF{}), \texttt{Contact-GraspNet} (\bCgnPartSCF{}), and \texttt{M2T2} (\bMttPartSCF{}). Across all eight generators, however, \emph{no} architecture withstands dual-camera occlusion: 12--24/52 tasks incur retrieval exact-mesh collisions once occluded backfaces and rear walls go unseen.
  \item \textbf{Tabletop GraspNet-1Billion detectors deliver strong contact recall yet still hit confined-space collision ceilings.} Evaluating \texttt{RNGNet}, \texttt{EconomicGrasp}, and \texttt{FineGrasp} natively in FetchBench's calibrated \texttt{cam\_left}/\texttt{cam\_right} camera frames (with the analytical GraspNet-1B-to-\texttt{panda\_hand} transform verified to 17--28\,mm median error against ground-truth GA grasps on \texttt{RigidObjDesk\_0}) preserves their single-view camera geometry without synthetic 360$^\circ$ distortion. All three generate highly reachable proposals (\bFinePartApp{}--\bRngPartApp{} pure approach vs.\ \bMttPartApp{}--\bVnPartApp{} for the five three-modality networks): \texttt{EconomicGrasp} achieves Track~B's highest \texttt{Partial-PC} physical grasp contact (\bEcoPartGrasp{}, 36/52), \texttt{RNGNet} overtakes \texttt{GraspGen} for 3rd overall at \textbf{\bRngPartSCF{}} (\bRngPartSCFCnt{}/52; 2/4 \emph{On Table}, 2/8 \emph{In Drawer}, 1/18 \emph{In Basket}), and \texttt{FineGrasp} reaches 2/4 (50\%) \emph{On Table} (\bFinePartSCF{} overall). Yet camera-frame tabletop priors still trigger heavy enclosure contacts (\bRngPartColA{}/\bRngPartColR{}, \bEcoPartColA{}/\bEcoPartColR{}, and \bFinePartColA{}/\bFinePartColR{} approach/retrieval collisions; 38.5\% \texttt{retrieval\_collision} failure mass on \texttt{EconomicGrasp} and \texttt{FineGrasp}), capping all three below $\mathrm{SE}(3)$ local edge networks (\bVnPartSCF{}) and leaving deep baskets (0--1/18) and tight shelves (2--3/22) largely unsolved.
\end{itemize}

\subsection{Joint Modular Pipeline SOTA (Track C1)}
\begin{table}[tb]
\centering
\caption{Track~C1 (Joint Grasp--Motion pipelines, zero ground-truth grasps) cross-matrix across 3 observation modalities.}
\label{tab:trackC1}
\footnotesize
\setlength{\tabcolsep}{3.6pt}
\begin{tabular}{@{}ll rrrr rrrr rrrr@{}}
\toprule
 & & \multicolumn{4}{c}{\textbf{Exact-Mesh}} & \multicolumn{4}{c}{\textbf{Full-PC}} & \multicolumn{4}{c}{\textbf{Partial-PC}} \\
\cmidrule(lr){3-6}\cmidrule(lr){7-10}\cmidrule(lr){11-14}
Method & Family & Orig. & SCF & Col & $t$(s) & Orig. & SCF & Col & $t$(s) & Orig. & SCF & Col & $t$(s) \\
\midrule
GraspGen + cuRobo-1451 & Diff+GPU & 21.2 & 19.2 & 1/1 & \underline{1.00} & \textbf{36.5} & \textbf{30.8} & 0/4 & \underline{0.91} & 25.0 & 15.4 & 2/21 & 1.07 \\
EdgeGrasp + cuRobo-1451 & SE3+GPU & 30.8 & \textbf{28.8} & 0/3 & \textbf{0.94} & \underline{26.9} & \underline{25.0} & 0/4 & \textbf{0.89} & 30.8 & 17.3 & 2/18 & 1.04 \\
GraspGen + VAMP & Diff+SIMD & \underline{32.7} & \underline{26.9} & 3/3 & 1.76 & \textbf{36.5} & \underline{25.0} & 1/7 & 1.19 & \textbf{34.6} & \textbf{21.2} & 1/18 & \underline{1.03} \\
EdgeGrasp + VAMP & SE3+SIMD & \textbf{34.6} & 21.2 & 6/6 & 1.64 & \underline{26.9} & 21.2 & 7/5 & 1.15 & \underline{32.7} & \underline{19.2} & 3/17 & \textbf{0.82} \\
M2T2 + VAMP & Trans+SIMD & 23.1 & 17.3 & 3/3 & 1.82 & 23.1 & 15.4 & 3/5 & 1.23 & 23.1 & \underline{19.2} & 4/8 & 1.33 \\
\bottomrule
\end{tabular}
\vspace{2pt}
\parbox{\linewidth}{\scriptsize\textit{Notes:} All rates use the full 52-task denominator (0/52 settling drops; $1/52 = 1.92$\,pp; single-seed runs). Orig.\ = Original FetchBench ($z\wedge x\wedge e$, \%); SCF = \texttt{StrictCF} zero-collision success (\%); Col = exact triangle-mesh collision counts on planned commands (App/Ret out of 52); $t$(s) = median per-task total planning wall time (scene build, grasp/IK, and planning, excluding MuJoCo stepping) on a single exclusive Ryzen~9~7950X + RTX~4090 host. \textbf{Bold} / \underline{underline} mark 1st / 2nd distinct values per column.}
\end{table}

Pairing grasp generators with fast SIMD and conservative GPU planners without ground-truth grasps (Table~\ref{tab:trackC1}, Figure~\ref{fig:trackB}(b)) surfaces two operational patterns:
\begin{itemize}
  \item \textbf{Complete-observation leaders and stochastic variance:} \texttt{GraspGen + cuRobo-1451} attains the single highest Track~C1 score on \texttt{Full-PC} (\textbf{\cGgCuroboFullSCF{}}, 16/52, \cGgCuroboFullColA{}/\cGgCuroboFullColR{} col., \cGgCuroboFullWall{}\,s), while \texttt{EdgeGraspNet + cuRobo-1451} leads \texttt{Exact-Mesh} (\textbf{\cEdgeCuroboMeshSCF{}}, 15/52, \cEdgeCuroboMeshColA{}/\cEdgeCuroboMeshColR{} col., \cEdgeCuroboMeshWall{}\,s) ahead of \texttt{GraspGen + VAMP} (\cGgVampMeshSCF{}, 14/52). Stochastic diffusion grasping paired with seed-based GPU trajectory optimization causes \texttt{GraspGen + cuRobo-1451} to swing from \cGgCuroboMeshSCF{} on \texttt{Exact-Mesh} to \cGgCuroboFullSCF{} on \texttt{Full-PC}---reinforcing why single-seed evaluations should be interpreted at coarse granularity.
  \item \textbf{Realistic \texttt{Partial-PC} SOTA ceiling:} \texttt{GraspGen + VAMP RRT-Connect} achieves \textbf{\cGgVampPartSCF{}} (\cGgVampPartSCFCnt{}/52) in \cGgVampPartWall{}\,s, tightly clustered within 1--2 tasks of \texttt{EdgeGraspNet + VAMP} (\cEdgeVampPartSCF{}, \cEdgeVampPartWall{}\,s), \texttt{M2T2 + VAMP} (\cMttVampPartSCF{}, \cMttVampPartWall{}\,s), and \texttt{EdgeGraspNet + cuRobo-1451} (\cEdgeCuroboPartSCF{}, \cEdgeCuroboPartWall{}\,s). Every \texttt{VAMP}-backed pipeline outperforms the locked \texttt{OMPL} Track~B pairings on \texttt{Partial-PC} (\bMttPartSCF{}--\bVnPartSCF{}) at 1.5--1.9$\times$ lower latency.
\end{itemize}

\subsection{Closed-Loop VLA, Agentic RUA, and Computer-Use SOTA (Tracks C2, D \& E)}
\begin{table}[tb]
\centering
\caption{Closed-loop manipulation evaluation across Track~C2 (zero-shot VLAs, dual RGB), Track~D (open-weight RGB-D Robot-Use Agents, Native IK vs.\ VAMP), and Track~E (cloud screenshot-and-click CUAs \texttt{gpt-6.3-astra} and \texttt{DeepSeek-V4.1-Flash-1214} across paired E1 \texttt{gui-basic} vs.\ E2 \texttt{gui-vamp} harnesses) on all 52 FetchBench tasks under exact triangle-mesh auditing. All success and grasp rates are in \%.}
\label{tab:closed_loop}
\scriptsize
\setlength{\tabcolsep}{3.0pt}
\begin{tabular}{@{}lll rrrrrr@{}}
\toprule
Track & Method & Sensor / Tool & Grasp & Fetch & Orig. & SCF & Col (A/R) & Wall (s) \\
\midrule
C2 (VLA) & $\pi_{0.5}$-DROID & Dual RGB & 0.0 & 0.0 & 0.0 & 0.0 & 31/0 & 9.20 \\
C2 (VLA) & $\pi_0$-FAST-DROID & Dual RGB & 0.0 & 0.0 & 0.0 & 0.0 & 30/0 & 19.3 \\
C2 (VLA) & $\pi_{0.5}$-LIBERO (Panda) & Dual RGB & 1.9 & 0.0 & 0.0 & 0.0 & 11/1 & 10.3 \\
\midrule
D (RUA) & Fast-RUA-4B (Native IK) & RGB-D+Code & 26.9 & 9.6 & 9.6 & 7.7 & 27/2 & 24.2 \\
D (RUA) & Fast-RUA-4B + VAMP & RGB-D+VAMP & 28.8 & 17.3 & 17.3 & \underline{15.4} & 27/3 & 25.0 \\
D (RUA) & Fast-RUA-9B (Native IK) & RGB-D+Code & 25.0 & 13.5 & 13.5 & 11.5 & 24/4 & 23.7 \\
D (RUA) & Fast-RUA-9B + VAMP & RGB-D+VAMP & 28.8 & 15.4 & 15.4 & \underline{15.4} & 22/2 & 23.8 \\
\midrule
E (CUA) & \texttt{gpt-6.3-astra} (Codex E1)$^{\diamond}$ & GUI Clicks & 26.9 & 5.8 & 5.8 & 3.8 & 30/4 & 300.0$^{\star}$ \\
E (CUA) & \texttt{gpt-6.3-astra} (Codex E2)$^{\diamond}$ & GUI+Depth+VAMP & \underline{57.7} & 34.6 & \underline{34.6} & \textbf{25.0} & 18/17 & 300.0$^{\star}$ \\
E (CUA) & \texttt{gpt-6.3-astra} (Freefall E1)$^{\diamond}$ & GUI Clicks & 28.8 & 1.9 & 1.9 & 1.9 & 34/8 & 201.6$^{\star}$ \\
E (CUA) & \texttt{gpt-6.3-astra} (Freefall E2)$^{\diamond}$ & GUI+Depth+VAMP$_{\text{FR3}}$ & \textbf{63.5} & 42.3 & \textbf{42.3} & 13.5 & 23/22 & 256.1$^{\star}$ \\
\midrule
E (CUA) & DeepSeek-V4.1-Flash (\texttt{low} E1)$^{\diamond}$ & GUI Clicks & 0.0 & 0.0 & 0.0 & 0.0 & 12/0 & 288.1$^{\star}$ \\
E (CUA) & DeepSeek-V4.1-Flash (\texttt{low} E2)$^{\diamond}$ & GUI+Depth+VAMP$_{\text{FR3}}$ & 25.0 & 0.0 & 0.0 & 0.0 & 13/10 & 299.6$^{\star}$ \\
E (CUA) & DeepSeek-V4.1-Flash (\texttt{max} E1)$^{\diamond}$ & CUA Clicks & 11.5 & 1.9 & 1.9 & 0.0 & 22/3 & 740.7$^{\ddagger}$ \\
E (CUA) & DeepSeek-V4.1-Flash (\texttt{max} E2)$^{\diamond}$ & CUA+Depth+VAMP$_{\text{FR3}}$ & 40.4 & 19.2 & 19.2 & 9.6 & 19/14 & 912.2$^{\ddagger}$ \\
E (CUA) & DeepSeek-V4.1-Flash (FF-off E1)$^{\diamond}$ & GUI Clicks & 0.0 & 0.0 & 0.0 & 0.0 & 1/0 & 9.79$^{\ddagger}$ \\
E (CUA) & DeepSeek-V4.1-Flash (FF-off E2)$^{\diamond}$ & GUI+Depth+VAMP$_{\text{FR3}}$ & 0.0 & 0.0 & 0.0 & 0.0 & 0/0 & 10.00$^{\ddagger}$ \\
\bottomrule
\end{tabular}
\vspace{2pt}
\parbox{\linewidth}{\scriptsize\textit{Notes:} All rates use the full 52-task denominator ($1/52 = 1.92$\,pp; single-seed runs). Tracks~C2/D ran on exclusive RTX~4090 hosts (EPYC~7352 for DROID; EPYC~75F3 for $\pi_{0.5}$-LIBERO; EPYC~7532 for \texttt{v2.1.0} Fast-RUA with 208 archived 60\,Hz trajectories). $\pi_{0.5}$-LIBERO, all four Track~D Fast-RUA runs, and all ten Track~E runs use \texttt{v2.1.0} 24-piece CoACD FR3 auditing (the two 0\%-grasp DROID runs used live \texttt{v2.0.0} single-hull meshes). $^{\diamond}$Track~E comprises five paired unsigned local studies (MuJoCo~3.10.0 CPU on i9-14900KF, 520 episodes / 333,644 frames offline-rechecked with 0 changed flags): \texttt{gpt-6.3-astra} (\texttt{low}) via direct Codex CLI and streaming Freefall, plus rolling alias \texttt{deepseek-flash} (\texttt{DeepSeek-V4.1-Flash-1214}) via direct JSON API (\texttt{low}), native CUA tool (\texttt{max}, full history), and streaming Freefall with thinking disabled (\texttt{FF-off}). $^{\star}$300\,s wall cap (timeouts score as failures); $^{\ddagger}$no wall cap (32-turn / 1,050-tick cap only; post-hoc 300\,s cutoff on \texttt{DeepSeek max E2} yields 1/52 = 1.9\% \texttt{StrictCF}, Table~\ref{tab:trackE_deepseek}). Closed-loop FCL auditing checks all executed \texttt{qpos} frames end-to-end; Col (A/R) reports obstacle/self-collision contacts separately from joint-limit excursions. \textbf{Bold} / \underline{underline} mark 1st / 2nd distinct values per column.}
\end{table}

\begin{figure}[tb]
  \centering
  \includegraphics[width=\linewidth]{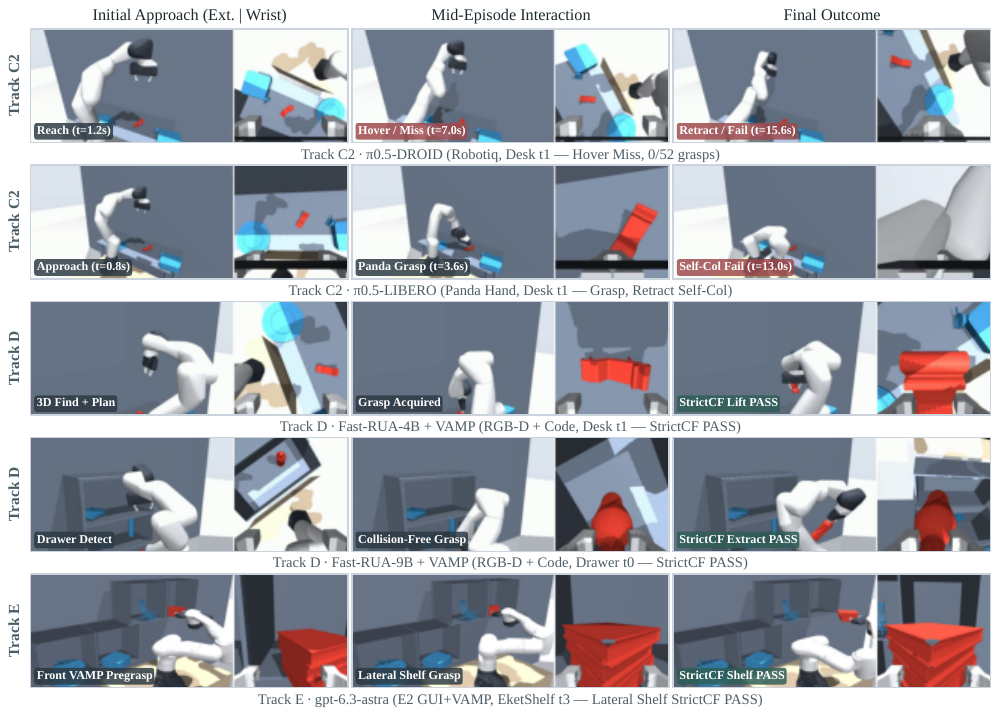}
  \caption{Cropped dual-view (exterior left, eye-in-hand right) frames from closed-loop Tracks~C2, D, and E. Row~1: zero-shot \texttt{$\pi_{0.5}$-DROID} (Robotiq~2F-85) on \texttt{Desk t1} hovers short of target. Row~2: native Panda-Hand \texttt{$\pi_{0.5}$-LIBERO} acquires a real grasp on \texttt{Desk t1} yet fails during retraction via self-collision. Rows~3--4: open-weight \texttt{Fast-RUA + VAMP} detecting, grasping, and extracting targets collision-free on \texttt{Desk t1} and \texttt{Drawer t0}. Row~5: screenshot-and-click \texttt{gpt-6.3-astra} (\texttt{E2 gui-vamp}) selecting \texttt{front} lateral entry, grasping, and extracting red books collision-free from an enclosed cube shelf (\texttt{EketShelf t3}).}
  \label{fig:closed_loop_strip}
\end{figure}

Closed-loop foundation systems separate into three clear tiers---zero-shot RGB VLAs, open-weight code-executing RGB-D RUAs, and frontier screenshot-and-click CUAs (Table~\ref{tab:closed_loop}, Figure~\ref{fig:closed_loop_strip}):
\begin{itemize}
  \item \textbf{Zero-shot VLAs stay at 0.0\% \texttt{StrictCF} even with a native Panda Hand.} Both DROID policies (\texttt{$\pi_{0.5}$-DROID}, \texttt{$\pi_0$-FAST-DROID}) generate brisk motions (median peak displacement $3.23\,$rad and $2.87\,$rad; gripper closure on 47/52 and 11/52 tasks) yet score \vPiFiveSCF{} \texttt{StrictCF} (\vPiFiveGraspCnt{}/52 grasps) with \vPiFiveColA{}/52 (\vPiFiveColAPct{}) and \vPiFastColA{}/52 (\vPiFastColAPct{}) exact-mesh obstacle collisions (plus 19 and 7 soft joint-limit excursions). We intentionally withhold FetchBench-specific fine-tuning because every competing method in Tracks~A--E is likewise evaluated off-the-shelf; granting in-domain supervision solely to VLAs would break cross-paradigm parity. On the open desk (\texttt{RigidObjDesk\_0}, Table~\ref{tab:vla_diag}), initializing DROID policies from an in-distribution neutral pose $q_0$ halves minimum palm distance to $0.17$--$0.18\,$m---matching the \textbf{10.7\,cm gripper-length mismatch} (21\,cm Robotiq~2F-85 vs.\ 10.3\,cm Panda Hand) and leaving fingertips 6--7\,cm above the target (0/16 grasps). Evaluating Physical Intelligence's \textbf{native MuJoCo Franka Panda-Hand} checkpoint (\texttt{$\pi_{0.5}$-LIBERO}, 0\,mm gripper mismatch, 20\,Hz \texttt{OSC\_POSE}, empirically sign-verified horizontal-flip preprocessing) isolates morphology from confined-space planning: palm distance shrinks to $0.10$--$0.12\,$m ($0.02$--$0.04\,$m fingertip TCP) and \texttt{$\pi_{0.5}$-LIBERO} acquires genuine zero-shot tabletop grasps (\vPiLibGraspCnt{}/52 main run on \texttt{Desk t1}; up to $+36.8\,$cm lifts across LIBERO-matched front-view calibration seeds), yet still scores \textbf{\vPiLibSCF{}} \texttt{StrictCF} across all 52 tasks with \textbf{0/48 grasps} on drawers, shelves, and baskets and \vPiLibColA{}/\vPiLibColR{} exact-mesh collisions (8/12 arm--hand self-collisions, plus 26/52 soft joint-limit excursions). Moreover, even FetchBench's open desk sits flush against a solid room wall at $x = 0.743\,$m, making LIBERO's behind-the-table $+1.32\,$m \texttt{agentview} physically unmountable in wall-backed home fixtures.
  \item \textbf{Open-weight \texttt{Fast-RUA-4B + VAMP} and \texttt{Fast-RUA-9B + VAMP} tie for open-weight closed-loop SOTA at \rBestSCF{} (\rBestSCFCnt{}/52).} Under unified \texttt{v2.1.0} 24-piece CoACD auditing (with all 208 60\,Hz trajectories archived and soft joint-limit excursions reported separately from hard obstacle contacts), combining multi-turn code reasoning with RGB-D \texttt{find}/\texttt{measure} tools places all four RUA variants in a 25.0\%--28.8\% (13--15/52) grasp band. Replacing straight-line \texttt{Native IK} with observed-depth 7-DoF \texttt{+VAMP} doubles \texttt{Fast-RUA-4B} from \rFourNatSCF{} (4/52; 10/1 soft limit excursions) to \textbf{\rFourVampSCF{}} (8/52; \rFourVampOff{} Original, 1 dirty fetch, improving \emph{In Drawer} from 2/8 to 4/8 and solving 2/22 open-front shelf tasks: \texttt{DeskWall t0} and \texttt{TriangleShelfDesk t0}), and lifts \texttt{Fast-RUA-9B} from \rNineNatSCF{} (6/52) to a tie at \textbf{\rNineVampSCF{}} (8/52) with \textbf{zero dirty fetches} (\rNineVampOff{} Original $=$ \rNineVampSCF{} \texttt{StrictCF}), \textbf{0/0 soft joint-limit excursions}, fewer collisions (\rNineVampColA{}/\rNineVampColR{} vs.\ \rFourVampColA{}/\rFourVampColR{}), 2/4 \emph{On Table}, 3/8 \emph{In Drawer}, and 3/18 \emph{In Basket}. Residual \texttt{+VAMP} approach collisions (22--27/52) stem from $\le 8\,$cm terminal insertion and Cartesian fallback, while enclosed shelves remain largely unsolved (0--2/22 across variants).
  \item \textbf{Screenshot-and-click \texttt{gpt-6.3-astra} validates geometric tool affordances across two independent clients, yet exposes a 28.8\,pp dirty-fetch trap and high cross-harness variance.} Operating solely via browser pixel clicks with no code tools, raw Cartesian control (\texttt{E1 gui-basic}) scores just \textbf{\eBasicSCF{}} (Codex, 2/52) and \textbf{\eFfBasicSCF{}} (Freefall, 1/52; both 0/22 shelves)---trailing even open-weight \texttt{Fast-RUA-4B Native IK} (\rFourNatSCF{}) and indicating that frontier multimodal reasoning alone does not overcome raw Cartesian blind spots. Upgrading the console to \texttt{E2 gui-vamp} produces consistent paired dominance over \texttt{E1} on byte-identical initial states in \emph{both} clients (Table~\ref{tab:trackE_diag}). Under direct Codex CLI, \texttt{E2} lifts grasps to \textbf{\eVampGrasp{}} (30/52) and \texttt{StrictCF} to \textbf{\eVampSCF{}} (\eVampSCFCnt{}/52; paired \textbf{\ePairedSCFWin{}--\ePairedSCFLoss{}}, exact McNemar $p = 9.8 \times 10^{-4}$), selecting \texttt{front} lateral entry on 70.6\% of pregrasps to break shelves at \textbf{\eVampShelfCnt{}/22 (\eVampShelfSCF{})} with zero dirty shelf successes, albeit hitting \eVampTimeout{}/52 timeouts at 300\,s (\eVampPassMed{}\,s solved median). Replicating Track~E through the persistent streaming \texttt{Freefall} client with FR3-patched \texttt{VAMP} cuts timeouts substantially (\eBasicTimeout{}$\to$\eFfBasicTimeout{} on E1, \eVampTimeout{}$\to$\eFfVampTimeout{} on E2; solved E2 median \eFfVampPassMed{}\,s) and raises \texttt{E2} to closed-loop's highest grasp rate (\textbf{\eFfVampGrasp{}}, 33/52) and Original Protocol score (\textbf{\eFfVampOff{}}, 22/52; paired Fetch 21--0, $p < 10^{-6}$). Yet exact triangle-mesh auditing exposes \textbf{\eFfVampDirty{}/22 dirty fetches (28.8\,pp audit gap)}, reducing \texttt{Freefall E2} to \textbf{\eFfVampSCF{}} (\eFfVampSCFCnt{}/52; \eFfVampShelfCnt{}/22 shelves; paired \eFfPairedSCFWin{}--\eFfPairedSCFLoss{} vs.\ E1, $p = 0.031$) as higher turn throughput drives 788 unguarded Cartesian nudges (vs.\ 553 under Codex CLI) whenever \texttt{VAMP} rejects tight goal poses. Replaying all 221 frozen Codex~E2 requests under identical inputs confirms that patching \texttt{VAMP} to FR3 7-joint bounds raises solver success from \eVampSolved{}/221 (23.1\%) to \textbf{\vFrPatchedSolved{}/221 (32.6\%)} ($+$\vFrGained{}/0), while revealing that 47 of the 72 legacy limit rejections were genuinely in goal collision (Table~\ref{tab:trackE_diag}). Finally, the two \texttt{E2} runs share only \eBothSCFCnt{} overlapping \texttt{StrictCF} passes across a \eUnionSCFCnt{}/52 (32.7\%) union; because they varied client grammar, scheduling, and the FR3 patch together, cross-batch differences reflect combined harness and stochastic variance rather than any single factor.
  \item \textbf{Cross-model CUA validation on \texttt{DeepSeek-V4.1-Flash-1214} confirms the same affordance split while exposing steep reasoning-effort and latency sensitivity.} Evaluating a second independent model family (\texttt{deepseek-flash} with FR3-patched \texttt{VAMP} on \texttt{E2}, Table~\ref{tab:trackE_deepseek}) reproduces every Track~E structural pattern across three harnesses. Under the same 300\,s budget and \texttt{low} reasoning JSON prompt as \texttt{gpt-6.3-astra}, \texttt{E1} scores 0/52 grasps while \texttt{E2} lifts grasps to \dLowVampGrasp{} (\dLowVampGraspCnt{}/52; paired 13--0, $p = 2.4 \times 10^{-4}$), yet both stall at 0/52 \texttt{StrictCF}. Switching to DeepSeek's native CUA tool with \texttt{max} reasoning, full multi-turn history, and no wall cap keeps \texttt{E1} at 0/52 \texttt{StrictCF} (6/52 grasps, 1/52 dirty drawer fetch, 740.7\,s median) while lifting \texttt{E2} to \textbf{\dMaxVampGrasp{}} grasps (21/52; paired 15--0, $p = 6.1 \times 10^{-5}$), \textbf{\dMaxVampOff{}} Original Protocol (10/52; paired 9--0, $p = 0.0039$), and \textbf{\dMaxVampSCF{}} \texttt{StrictCF} (\dMaxVampSCFCnt{}/52, all 5 confirmed holding with zero joint-limit overshoot; \dMaxVampShelfCnt{}/22 shelves including unique pass \texttt{LargeShelf t1}, plus \dMaxVampDrawerCnt{}/8 drawers; 5/10 dirty fetches = 9.6\,pp audit gap) at a steep \textbf{912.2\,s} median wall time (\dMaxVampPassMed{}\,s on passes; post-hoc 300\,s cutoff yields only 1/52 = 1.9\% completed \texttt{StrictCF}). Conversely, running streaming Freefall with thinking disabled collapses completely to 0/52 \texttt{StrictCF} (only 3/52 E1 and 1/52 E2 tasks even move the robot before early \texttt{model\_stop} at $\sim$10\,s after clicking empty background). As with \texttt{gpt-6.3-astra}, cross-harness DeepSeek runs vary reasoning, history, interface, and time cap simultaneously and cannot be attributed to a single factor.
\end{itemize}

\section{Cross-Paradigm Pathology: Why Modern Manipulation Still Fails}

\begin{figure}[tb]
  \centering
  \includegraphics[width=\linewidth]{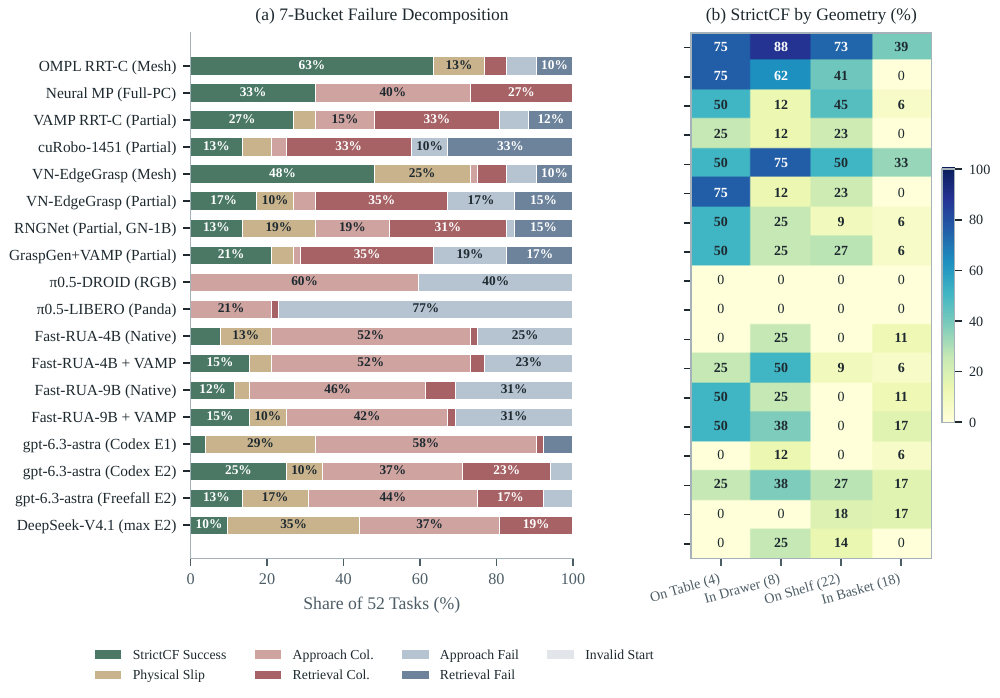}
  \caption{(a)~Mutually exclusive 7-bucket failure decomposition across leading systems from all six paradigms (denominator $= 52$). (b)~Per-geometry \texttt{StrictCF} heatmap across \emph{On Table} ($n=4$), \emph{In Drawer} ($n=8$), \emph{On Shelf} ($n=22$), and \emph{In Basket} ($n=18$), highlighting the open-tabletop vs.\ enclosed-container cliff, \texttt{Neural MP}'s 0/18 basket ceiling, and Track~E \texttt{E2} CUAs breaking through on shelves (\texttt{gpt-6.3-astra}: 18\%--27\%; uncapped \texttt{DeepSeek-V4.1-Flash}: 14\%) via \texttt{front} lateral entry.}
  \label{fig:failures}
\end{figure}

Aggregating all \fbTotalRuns{} evaluations into the 7-bucket failure decomposition and per-geometry heatmap (Figure~\ref{fig:failures}) confirms that these low headline numbers stem from real structural gaps rather than an unfair benchmark.
On the open \emph{On Table} subset ($n=4$), leading systems across paradigms succeed readily---\texttt{OMPL RRT-Connect (Mesh)}, \texttt{Neural MP (Full-PC)}, and \texttt{VN-EdgeGraspNet (Partial-PC)} each achieve \textbf{75\%} \texttt{StrictCF}, \texttt{GraspGen + VAMP}, \texttt{RNGNet}, and \texttt{FineGrasp} (\texttt{Partial-PC}) each reach \textbf{50\%}, and closed-loop \texttt{Fast-RUA-9B + VAMP} acquires \textbf{4/4 (100\%)} physical grasps.
Once everyday enclosures enter (\emph{On Shelf} $n=22$ and \emph{In Basket} $n=18$, 77\% of FetchBench), those same paradigms break down along four shared failure modes:

\begin{enumerate}
  \item \textbf{The partial-view carried-object blind spot and Optimistic Free-Space Effect.} Under \texttt{Partial-PC}, elevated dual cameras resolve front apertures well enough for 56\%--100\% pure-approach rates (exceeding 75\% for most planners and grasp pipelines, and reaching 86.5\%--98.1\% across GraspNet-1Billion detectors), yet occlude rear shelf decks, lower basket walls, and object backfaces. Missing back-wall points create an \emph{Optimistic Free-Space Effect}: conservative planners that reject tight exact-mesh apertures suddenly pass start/goal checks under \texttt{Partial-PC} (\texttt{cuRobo-1451} approach rises from \mCuroboHiMeshApp{} to \mCuroboHiPartApp{}; \texttt{VAMP} retrieval rises from 44\%--48\% on \texttt{Exact-Mesh} to 65\%--69\% on \texttt{Partial-PC}; \texttt{M2T2 + VAMP} even edges higher on \texttt{Partial-PC}, \cMttVampPartSCF{} vs.\ \cMttVampFullSCF{} \texttt{Full-PC}). When the arm backs out carrying a rigid target, however, the expanded swept volume immediately penetrates unobserved geometry, driving 31\%--38\% \texttt{retrieval\_collision} failure mass across \texttt{VAMP}, \texttt{cuRobo-1451}, \texttt{VN-EdgeGraspNet}, \texttt{GraspGen + VAMP}, and all three GraspNet-1Billion detectors (Figure~\ref{fig:failures}(a)).
  \item \textbf{Container-rim geometry and unverified neural rollouts.} Even with ground-truth grasps and full point clouds, \texttt{Neural MP} drops from 75\% on \emph{On Table} to \textbf{0/18 (0\%)} on \emph{In Basket} (Figure~\ref{fig:failures}(b)) while losing 23.1--26.9\,pp to exact-mesh collisions across the suite. Learned policies trained primarily on tabletop and shallow cubby layouts lack both hard obstacle clearance constraints and the vertical rim-clearance trajectories required by deep bins, whereas \texttt{M$\pi$Nets} fails retrieval entirely (0/52) without in-hand carried-object conditioning.
  \item \textbf{The compound zero-shot VLA transfer gap beyond gripper morphology.} Controlled 28-episode diagnostics (Table~\ref{tab:vla_diag}) separate embodiment offset from deeper architectural bottlenecks: while DROID VLAs stall at 0/52 grasps due to a 10.7\,cm Robotiq~2F-85 vs.\ Panda Hand length mismatch, tucked start-pose shift ($q_1 = -1.20$, $q_5 = 0.98$, $>3\sigma$ below DROID's 1st percentile), and untextured sim-to-real appearance gap, eliminating both gripper mismatch and simulator-engine shift via native MuJoCo Panda-Hand \texttt{$\pi_{0.5}$-LIBERO} restores tabletop contact (1/52 main grasp; 2--4\,cm desk TCP distance) yet still leaves 0/48 enclosed-container grasps, 11/1 exact-mesh contacts (dominated by retraction self-collisions), and zero lateral shelf entry---showing that tabletop-trained VLAs lack both multi-view spatial generalization and explicit 3D collision constraints.
  \item \textbf{Tool leverage vs.\ top-down priors and 35\,N physical grasp slip.} Across Tracks~D and E, geometric tool affordances outweigh raw model scale. Equipping a 4B VLM with observation-driven 7-DoF \texttt{VAMP} delivers a larger \texttt{StrictCF} jump (\rFourNatSCF{} $\to$ \rFourVampSCF{}) than scaling to 9B without motion planning (\rNineNatSCF{}), and ties 9B \texttt{+VAMP} at \rBestSCF{} (8/52), while LIBERO-inherited top-down wrist priors ($\text{pitch} \approx 90^\circ$) still leave all four \texttt{Fast-RUA} variants at 0--2/22 on \emph{On Shelf}. Track~E echoes this pattern across two cloud model families: raw Cartesian clicking (\texttt{E1}) scores 0.0\%--\eBasicSCF{} (0/22 shelves), whereas \texttt{E2} jumps to \textbf{4--6/22 (18.2\%--27.3\%) on \emph{On Shelf}} for \texttt{gpt-6.3-astra} and \textbf{3/22 (13.6\%)} for uncapped \texttt{DeepSeek-V4.1-Flash (max)} precisely because the console exposes a \texttt{front} lateral-entry toggle paired with depth-backprojected pregrasp and \texttt{VAMP}---while also showing that higher turn throughput without collision-checked micro-motions (\texttt{Freefall E2}) turns 22/52 physical retrievals into 15/22 dirty fetches. Finally, across collision-free non-neural open-loop plans, realistic 35\,N clamping still leaves 5.8\%--25.0\% \texttt{physical\_grasp\_slip} among Figure~\ref{fig:failures}'s leading pipelines (and up to 28.8\% on \texttt{EdgeGraspNet} \texttt{Exact-Mesh}) on elongated or heavy targets during rapid extraction.
\end{enumerate}

\section{Architectural Synthesis and Scope Boundaries}
\label{sec:synthesis}

Placing all six paradigms on a single exact-mesh scale highlights complementary bottlenecks across motion planning, 6-DoF grasping, 3D perception, and closed-loop foundation models.
Rather than pointing to a single winning school, our 74-run audit suggests specific next priorities for each community and a natural architectural division of labor across them:

\begin{itemize}
  \item \textbf{Motion planning (Track~A): shifting focus from static search speed to representation fidelity and reusable safety primitives.} On exact geometry, classical FCL search (\texttt{OMPL RRT-Connect}, \mOmplMeshSCF{}) maintains a wide margin over voxelized SIMD, sphere-based GPU optimization, and neural policies. Under realistic \texttt{Partial-PC}, however, classical, SIMD, and neural planners cluster within 26.9\%--30.8\% (and patching \texttt{VAMP} to full FR3 joint bounds leaves Track~A \texttt{StrictCF} net-invariant). In this regime, marginal gains in single-shot static search speed appear secondary to narrowing collision-representation distortion (10\,mm voxels or coarse spheres vs.\ concave geometry), adding hard geometric verification to neural rollouts (which currently lose 23.1--26.9\,pp to collisions and score 0/18 on baskets), and deploying sub-second planners (\texttt{VAMP}, \texttt{cuRobo-1451}) as deterministic collision-checking primitives inside closed-loop systems.
  \item \textbf{6-DoF grasping and 3D perception (Tracks~B \& C1): moving beyond single-view tabletop contact scoring.} All eight public grasp networks plateau at 7.7\%--17.3\% \texttt{StrictCF} under \texttt{Partial-PC}, even though camera-frame GraspNet-1Billion detectors already reach 86.5\%--98.1\% pure approach and up to 69.2\% physical grasp contact. Because occluded rear walls and object backfaces trigger the Optimistic Free-Space Effect (31\%--38\% \texttt{retrieval\_collision}), open-tabletop grasp AP alone is an incomplete proxy for enclosed retrieval. Coupling 6-DoF grasp generation with extraction-path awareness and active pre-retrieval scanning or learned 3D scene completion directly targets the perception bottleneck capping static open-loop pipelines at \cGgVampPartSCF{}.
  \item \textbf{Closed-loop foundation models (Tracks~C2, D \& E): clarifying zero-shot reasoning, VLA placement, and System~2 trade-offs.} Cross-track evidence helps separate capability from abstraction boundary across three active debates:
  (i)~\emph{Zero-shot reasoning and the affordance cliff:} Cloud CUAs exhibit genuine zero-shot spatial strategy and visual error recovery from 2D screenshots---choosing \texttt{front} lateral entry on 47\%--73\% of pregrasps, solving 3--6/22 shelves, and acquiring 40.4\%--63.5\% grasps---yet drop to 0.0\%--\eBasicSCF{} (0/22 shelves) under raw Cartesian clicks (\texttt{E1}). General multimodal reasoning therefore transfers effectively to task strategy and recovery when grounded in 3D geometric tools, while struggling to replace metric kinematics directly from pixels.
  (ii)~\emph{Zero-shot VLAs and where learned policies fit:} Monolithic zero-shot VLAs remain at 0.0\% \texttt{StrictCF} even after eliminating gripper-length and simulator mismatch with native Panda-Hand \texttt{$\pi_{0.5}$-LIBERO} (0/48 enclosed grasps, 8/12 self-collisions), illustrating the brittleness of entangling camera calibration, embodiment geometry, and global 3D obstacle avoidance inside one black-box policy without in-domain adaptation. This finding does not argue that visuomotor policies are obsolete: FetchBench++ excludes contact-rich deformable tasks, and even collision-free geometric plans experience 5.8\%--25.0\% \texttt{physical\_grasp\_slip} under 35\,N clamping, suggesting that localized, high-frequency, TCP-normalized contact control remains a natural role for learned visuomotor skills.
  (iii)~\emph{Limits of pure System~2 control:} Three empirical constraints temper expectations that slow cloud reasoning models (``System~2'') alone can subsume low-level control: collapse without 3D tools (0.0\%--\eBasicSCF{} on \texttt{E1}), a 100$\times$--900$\times$ latency gap tightly coupled to test-time reasoning (\texttt{DeepSeek max E2} reaches \dMaxVampSCF{} at 912.2\,s median, falling to 1.9\% at a post-hoc 300\,s cutoff and 0.0\% at \texttt{low}/300\,s or thinking-off), and the dirty-fetch trade-off (\eFfVampDirty{}/22 dirty fetches under \texttt{Freefall E2}, 5/10 under \texttt{DeepSeek max E2}), indicating that hard clearance constraints are more reliably guaranteed by deterministic geometry than by soft reasoning alone.
  \item \textbf{Toward a complementary layered stack (\texttt{System~1.5 + System~0.5}, plus local \texttt{System~1}).} Taken together, the six tracks point toward a pragmatic division of labor rather than one paradigm displacing the others. Slow frontier reasoning (\textbf{System~2}) is well positioned as an offline zero-shot strategy explorer and demonstration generator rather than an online controller. A compact local embodied orchestrator (\textbf{System~1.5}, along Track~D's direction---where local 4B/9B \texttt{Fast-RUA + VAMP} already reaches \rBestSCF{} in 24--25\,s, exceeding uncapped 912\,s \texttt{DeepSeek max E2} on \texttt{StrictCF}) can handle semantic planning, viewpoint decisions, and closed-loop retry at second-scale latency. Semantically parameterized, geometry-verified robotics APIs (\textbf{System~0.5}, evolving directly from Tracks~A, B, and C1---combining active 3D perception, lateral-capable 6-DoF grasp proposals, and collision-shielded sub-second motion and retrieval planning) can provide deterministic kinematic and collision guarantees without unguarded Cartesian fallbacks. Finally, localized high-frequency visuomotor policies (\textbf{System~1}, corresponding to TCP-normalized short-horizon VLAs) can focus on the final centimeters of slip-aware, compliant, or non-rigid contact inside a geometrically verified envelope.
\end{itemize}

\paragraph{Scope boundaries and reproducibility.}
This architectural synthesis is an empirical interpretation of confined rigid-body retrieval rather than a claimed new system, and five scope boundaries qualify all findings (alongside the trajectory-scope and sensor-rig conventions in Section~\ref{sec:instrument}):
\begin{enumerate}
  \item \textbf{Task domain:} FetchBench++ covers single-arm 7-DoF rigid-body retrieval in static fixtures, excluding articulated doors/drawers, deformables, and bimanual tasks.
  \item \textbf{Simulator and mesh parity:} MuJoCo eliminates Isaac~Gym settling drops and matches 35\,N steady-state clamping (MuJoCo~4.1.0 across Tracks~A--D; MuJoCo~3.10.0 CPU on Track~E), yet cross-engine micro-slip parity against PhysX remains unverified. Seventy-two of 74 primary runs share identical \texttt{v2.1.0} 24-piece CoACD auditing; only the two 0\%-fetch DROID VLA runs used live \texttt{v2.0.0} single-hull meshes, where 0/52 Fetch bounds their \texttt{StrictCF} at 0.0\% regardless of link-mesh resolution.
  \item \textbf{Off-the-shelf policy regime:} To preserve cross-paradigm parity, no evaluated system receives FetchBench-specific fine-tuning or RL post-training. Track~C2 therefore measures \emph{zero-shot} transfer of DROID VLAs and native Panda-Hand \texttt{$\pi_{0.5}$-LIBERO}, and Track~D evaluates SFT-only \texttt{Fast-RUA} under LIBERO-derived prompts and HSV localization.
  \item \textbf{Track~E CUA study scope:} Track~E serves as a controlled paired affordance probe across two cloud model families (\texttt{gpt-6.3-astra} and rolling alias \texttt{deepseek-flash} / \texttt{DeepSeek-V4.1-Flash-1214}; unsigned local studies offline-rechecked across 520 episodes / \eAllRecheckStates{} states with 0 changed flags) under 300\,s or uncapped interactive budgets (up to 912\,s median on \texttt{DeepSeek max E2}) not directly comparable to 60\,s open-loop or 20\,s C2/D budgets. Its \texttt{E2}-vs.-\texttt{E1} gain reflects the bundled depth-backprojection, lateral-alignment, red-pixel carried-cloud, and \texttt{VAMP} assistance package rather than motion planning alone, and cross-harness comparisons confound reasoning mode, history, client grammar, scheduling, time cap, and the FR3 planner patch.
  \item \textbf{Single-seed granularity:} All \fbTotalRuns{} entries are single-seed runs ($1/52 = 1.92\,$pp; exact McNemar $p$-values apply only to within-batch paired E2 vs.\ E1), making multi-seed confidence intervals a natural next extension.
\end{enumerate}
Both \href{https://github.com/IRMVLab/fetchbench-protocol}{\texttt{fetchbench-protocol v2.1.0}} (MIT License) and \href{https://github.com/IRMVLab/fetchbench-leaderboard}{\texttt{fetchbench-leaderboard}}---with schema validation, commit-SHA verification, immutable Tier-1 trajectory archives backed by Ed25519 receipts, and an interactive bilingual leaderboard webpage at \url{https://irmvlab.github.io/fetchbench-leaderboard/}---are publicly released for ongoing community tracking.

\section{Conclusion}

We audited \fbTotalRuns{} evaluations across six manipulation paradigms on 52 confined-space retrieval tasks under exact triangle-mesh collision checking (\texttt{StrictCF}).
Under realistic partial observation, open-source modular pipelines (\texttt{GraspGen + VAMP}) lead at \textbf{\cGgVampPartSCF{}} (\cGgVampPartSCFCnt{}/52), open-weight RGB-D RUAs (\texttt{Fast-RUA-4B + VAMP} and \texttt{Fast-RUA-9B + VAMP}) tie at \textbf{\rBestSCF{}} (\rBestSCFCnt{}/52), and zero-shot VLAs (both DROID and native Panda-Hand \texttt{$\pi_{0.5}$-LIBERO}) remain at \textbf{0.0\%}.
Operating a depth-assisted \texttt{VAMP} GUI console, cloud screenshot-and-click CUAs span \textbf{\eFfVampSCF{}--\eVampSCF{}} (7--13/52, 300\,s cap) on \texttt{gpt-6.3-astra} and \textbf{\dMaxVampSCF{}} (\dMaxVampSCFCnt{}/52, uncapped \texttt{max} reasoning; 0.0\% at \texttt{low}/300\,s) on \texttt{DeepSeek-V4.1-Flash-1214}---still 38.5--53.8\,pp below oracle-grasp exact-mesh planning (\mOmplMeshSCF{}, 33/52; 42.3--63.5\,pp below for open-source realistic tracks).

Three empirical findings cut across all six paradigms.
First, strong open-tabletop performance---across tabletop-trained grasp detectors and generalist policies alike---hides deployment-blocking collisions once shelves, drawers, and deep bins remove overhead clearance.
Second, displacement-only metrics systematically overstate readiness by 9.6--28.8\,pp across partial-view planners, coarse-sphere optimizers, neural rollouts, and high-throughput GUI agents (\eFfVampDirty{}/22 dirty fetches under \texttt{Freefall E2}).
Third, in closed-loop control, lateral-capable 3D pregrasp and collision-planning primitives lift enclosed shelf retrieval from 0--2/22 to 3--6/22 (paired 11--0 and 6--0 wins over raw Cartesian clicking on \texttt{gpt-6.3-astra}), whereas raw Cartesian control or top-down priors stall regardless of model scale.

By releasing the drop-free \texttt{FetchBench++} (\texttt{v2.1.0}) protocol with SHA-256-locked concave CoACD auditing alongside an Ed25519-signed Tier-1 public leaderboard, this audit offers a common yardstick for advancing all layers of the manipulation stack: active pre-retrieval perception and collision-shielded semantic-geometric primitives (\texttt{System~0.5}), compact local closed-loop orchestration (\texttt{System~1.5}), and TCP-normalized localized contact policies (\texttt{System~1}).

\section*{Acknowledgments}
We sincerely thank Beining Han, Meenal Parakh, Derek Geng, Jack~A.\ Defay, Luyang Gan, and Jia Deng~\citep{han2024fetchbench} for creating FetchBench and releasing its procedural scene suite and grasp annotations.
We also thank the authors and maintainers of MuJoCo, FCL, OMPL, VAMP, cuRobo, Neural~MP, M$\pi$Nets, EdgeGraspNet, M2T2, Contact-GraspNet, GraspGen, RNGNet, EconomicGrasp, FineGrasp, DROID, OpenPI, and Fast-RUA for releasing the open-source code and pretrained weights that enabled this six-paradigm audit.

\setlength{\bibsep}{2.0pt}
{\footnotesize
\bibliographystyle{plainnat}
\bibliography{references}
}

\appendix
\section{Upstream Provenance, Adapter Parity, and VLA Diagnostic}
\label{app:provenance}

Table~\ref{tab:provenance} records the public repository or runtime, release/branch qualifier where applicable, and pinned commit SHA or client version for every evaluated system across all \fbTotalRuns{} runs.
Table~\ref{tab:adapters} summarizes the exact per-adapter configuration and fairness-relevant implementation details referenced in Section~\ref{sec:matrix}.
Table~\ref{tab:vla_diag} reports the 28-episode controlled open-desk diagnostic referenced in Track~C2, Table~\ref{tab:trackE_diag} details the paired \texttt{gpt-6.3-astra} diagnostics and VAMP FR3-limit isolation study, and Table~\ref{tab:trackE_deepseek} details all six \texttt{DeepSeek-V4.1-Flash-1214} Track~E runs and post-hoc deadline cutoffs.

\begin{table}[htbp]
\centering
\caption{Pinned upstream provenance for all evaluated systems across Tracks~A--E.}
\label{tab:provenance}
\scriptsize
\setlength{\tabcolsep}{4pt}
\begin{tabular}{@{}llll@{}}
\toprule
System / Codebase & Venue & Public Repository / Runtime & Commit / Version \\
\midrule
FetchBench Assets & CoRL 2024 & \texttt{princeton-vl/FetchBench-CORL2024} & \texttt{2ed02606} \\
\texttt{fetchbench-protocol} & v2.1.0 & \texttt{IRMVLab/fetchbench-protocol} & \texttt{9689dcac} / \texttt{3880b948} \\
OMPL (RRT-C, BIT*) & IEEE RAM 2012 & \texttt{ompl/ompl} & \texttt{9bf017da} \\
VAMP (RRT-C, FCIT*) & ICRA 2024 / 2025 & \texttt{KavrakiLab/vamp} & \texttt{7a5052da} \\
cuRoboV2-Fast & ICRA 2023 & \texttt{NVlabs/curobo} (\texttt{curobov2\_release}) & \texttt{457b658d} \\
Neural MP & IROS 2025 & \texttt{mihdalal/neuralmotionplanner} & \texttt{5b1e7095} \\
M$\pi$Nets & CoRL 2022 & \texttt{NVlabs/motion-policy-networks} & \texttt{42ff07bb} \\
EdgeGraspNet / VN & ICRA 2023 & \texttt{HaojHuang/Edge-Grasp-Network} & \texttt{4a38e4a0} \\
M2T2 & CoRL 2023 & \texttt{NVlabs/M2T2} & \texttt{be2e5f6f} \\
Contact-GraspNet (PT) & ICRA 2021 & \texttt{elchun/contact\_graspnet\_pytorch} & \texttt{2d71da4e} \\
GraspGen & ICRA 2026 & \texttt{NVlabs/GraspGen} & \texttt{2dd8852e} \\
RNGNet & CoRL 2024 & \texttt{THU-VCLab/RegionNormalizedGrasp} & \texttt{25a60d0a} \\
EconomicGrasp & ECCV 2024 & \texttt{iSEE-Laboratory/EconomicGrasp} & \texttt{4119bdcd} \\
FineGrasp & arXiv 2025 & \texttt{HorizonRobotics/robo\_orchard\_lab} & \texttt{c2e558a2} \\
OpenPI ($\pi_{0.5}$, $\pi_0$-FAST) & CoRL/RSS 2025 & \texttt{Physical-Intelligence/openpi} & \texttt{215abfb2} \\
Fast-RUA (4B/9B SFT) & arXiv 2026 & \texttt{roboterax/Fast-RUA} & \texttt{2f4056a5} \\
\texttt{gpt-6.3-astra} (Track~E) & Proprietary 2026 & Codex CLI (\texttt{low}, tools off, local studies) & \texttt{0.167.0-alpha.4.1} \\
Freefall (Track~E \texttt{v2}) & MIT 2026 & \texttt{walidboulanouar/freefall} (provider + parser) & \texttt{d61d944c} \\
\texttt{DeepSeek-V4.1-Flash} & Cloud 2026 & \texttt{api.deepseek.com} (rolling \texttt{deepseek-flash}) & \texttt{1214} \\
\bottomrule
\end{tabular}
\end{table}

\begin{table}[htbp]
\centering
\caption{Per-adapter implementation settings and fairness-relevant disclosures across Tracks~A--E (\texttt{v2.1.0}).}
\label{tab:adapters}
\scriptsize
\setlength{\tabcolsep}{3.8pt}
\begin{tabular}{@{}llp{10.6cm}@{}}
\toprule
Track & System(s) & Key Adapter Settings \& Fairness Disclosures \\
\midrule
A & OMPL RRT-C / BIT* & Exact FCL meshes on \texttt{Exact-Mesh}; 5\,mm voxels on PC; $0.015\,$rad path-check step; world-$Z$ carried-object alignment; carried-object vs.\ arm (\texttt{link0--5}) self-collision enabled; 48-pose $\times$ 6-seed collision-screened CPU IK. \\
A & VAMP RRT-C / FCIT* & Precompiled Panda kinematics ($q_6 \le 3.7525\,$rad vs.\ FR3 $4.5169\,$rad); 10\,mm voxelized surface clouds on \texttt{Exact-Mesh}; 48-pose $\times$ 6-seed CPU DLS-IK; \texttt{FCIT*} queries nearest 4 valid goals sequentially (\texttt{batch=100, max\_iter=5000}) to avoid multi-goal reverse-tree OOM. \\
A & cuRoboV2-Fast & NVIDIA default 61-sphere FR3 YAML vs.\ \texttt{fetchbench-protocol} custom 1,451-sphere conservative FR3 YAML; GPU ESDF grasp candidate pre-filtering across up to 200 candidates. \\
A & Neural MP & Isolated \texttt{fishbotics/\allowbreak pointnet2\_ops@v3.2.0}; 64-rollout sampling TTO (16 IK goals $\times$ 4 rollouts), batched GPU 2\,cm cloud-proximity ranking without hard collision rejection; stratified 4,096-pt workspace sampling; \texttt{-\mbox{-}in-hand} conditioning; collision-checked terminal snap ($\le 0.30\,$rad). \\
A & M$\pi$Nets & Identical \texttt{fishbotics/\allowbreak pointnet2\_ops@v3.2.0} environment; IK-screened 128-pt EE goal cloud (\texttt{with\_base\_link=True}, 150-step horizon); verified 14/15 (93.3\%) on official Zenodo \texttt{hybrid\_solvable\_problems.pkl}. \\
\midrule
B & EdgeGrasp / VN & Exact triangle normals (\texttt{Exact-Mesh}), outward consistent normals (\texttt{Full-PC}), multi-view camera-oriented normals across both cameras (\texttt{Partial-PC}); deterministic seed 42; $dz = -0.045\,$m; scene-conditioned. \\
B & M2T2 / CGN / GraspGen & Scene-conditioned \texttt{M2T2} and \texttt{Contact-GraspNet} (\texttt{forward\_passes=5}); object-only \texttt{GraspGen} (segmented target cloud only, no scene context); all capped at 200 ranked $\mathrm{SO}(3)$-verified grasps under locked OMPL \texttt{RRT-Connect}. \\
B & RNGNet / Eco. / FineGrasp & Native \texttt{Partial-PC} dual-view camera-frame inference (\texttt{cam\_left}/\texttt{cam\_right}); \texttt{RNGNet} takes RGB-D + target mask; \texttt{EconomicGrasp}/\texttt{FineGrasp} run MinkUNet (512 target + 512 scene FPS seeds; camera-oriented normals for \texttt{FineGrasp}); target-filtered 1\,cm/15$^\circ$ NMS, Panda 8.2\,cm width/CD priority, analytical GraspNet-1B $\to$ \texttt{panda\_hand} frame (17--28\,mm GT-verified), locked OMPL cap 200. \\
\midrule
C2 & $\pi_{0.5}$ / $\pi_0$-FAST (DROID) & Single 3/4 exterior + wrist 16:9 RGB padded to $224\times 224$; fixed prompt; verbatim 15\,Hz DROID Polymetis velocity control ($q_{\text{tgt}} = \mathrm{clip}(q + 0.20\,v)$, horizon 8, binary gripper, 300 steps = 20\,s); 10.3\,cm Panda Hand vs.\ 21\,cm Robotiq~2F-85. \\
C2 & $\pi_{0.5}$-LIBERO (Panda) & Native 10.3\,cm Panda Hand (TCP $+0.097\,$m, 0\,mm mismatch); unobstructed 3/4 exterior + robosuite eye-in-hand wrist (\texttt{hflip} verified via X/Y servoing sign check); 8D LIBERO-aligned EEF/gripper state; verbatim 20\,Hz \texttt{OSC\_POSE} world-frame delta EEF ($\pm 5\,$cm, $\pm 0.5\,$rad, \texttt{replan=5}, 400 steps = 20\,s) via MuJoCo 6$\times$7 DLS Jacobian; \texttt{v2.1.0} CoACD audit. \\
D & Fast-RUA 4B / 9B & SFT-only weights via vLLM; official LIBERO prompt + FetchBench addendum; thinking mode disabled; max 8 turns / 350 steps; exterior (\texttt{cam\_iso\_left}) + wrist RGB-D with HSV \texttt{find}/\texttt{measure} (no GT masks); \texttt{+VAMP} builds obstacle clouds from \texttt{cam\_left}/\texttt{cam\_right} depth for macro moves $>8\,$cm and falls back to Cartesian IK for $\le 8\,$cm insertion or timeout; \texttt{v2.1.0} 24-piece CoACD audit with all 208 60\,Hz trajectories archived. \\
E & \texttt{gpt-6.3-astra} (E1/E2) & Proprietary cloud model (\texttt{low} reasoning) via Codex (\texttt{0.167.0-alpha.4.1}): ephemeral JSON CLI (\texttt{v1}) and persistent streaming Freefall (\texttt{d61d944c}, FR3-patched VAMP on E2); $1440\times 840$ Playwright Chrome screenshots (\texttt{cam\_iso\_left} + wrist RGB) + up to 8 pixel clicks + 400-char note/turn; 300\,s / 32 turns / 1,050 ticks (timeouts fail); MuJoCo~3.10.0 CPU + \texttt{v2.1.0} CoACD (208 ep.\ / 162,816 states offline-rechecked, 0 changed flags). E1: 5--100\,mm Cartesian IK + $5^\circ$/$15^\circ$ rot.; E2: pixel depth backprojection to 60\,mm \texttt{top}/\texttt{front} ($\pm 90^\circ$) pregrasp, $\le 100\,$mm lateral align, red-pixel carried cloud, and observed-depth \texttt{VAMP}. \\
E & \texttt{DeepSeek-V4.1-Flash} & Rolling alias \texttt{deepseek-flash} (\texttt{1214}) on identical $1440\times 840$ console with FR3-patched VAMP on E2 across three paired studies (312 ep.\ / \dRecheckStates{} states offline-rechecked, 0 changed flags): direct JSON API (\texttt{low}, 300\,s cap), native CUA tool (\texttt{max}, full history, uncapped wall time), and streaming Freefall (thinking disabled, uncapped). \\
\bottomrule
\end{tabular}
\end{table}

\begin{table}[htbp]
\centering
\caption{Controlled 28-episode Track~C2 diagnostic on the open tabletop scene (\texttt{RigidObjDesk\_0}, 4 tasks $\times$ 7 policy/posture/view configurations) contrasting cross-embodiment DROID policies (Robotiq~2F-85, 15\,Hz velocity) against native MuJoCo Franka Panda-Hand \texttt{$\pi_{0.5}$-LIBERO} (20\,Hz \texttt{OSC\_POSE}).}
\label{tab:vla_diag}
\scriptsize
\setlength{\tabcolsep}{2.4pt}
\begin{tabular}{@{}ll rrrrrr@{}}
\toprule
Policy & Posture / View & Grasp & SCF & Col. & Close Cmds & Palm Dist.\ (m) & Med.\ $\max\|\Delta q\|$ \\
\midrule
$\pi_{0.5}$-DROID & FetchBench \texttt{q\_start} & 0/4 & 0/4 & 1/4 & 4/4 (max 116) & 0.31--0.59 & 3.12 \\
$\pi_{0.5}$-DROID & DROID-ready $q_0$ & 0/4 & 0/4 & 0/4 & 3/4 (max 154) & 0.17--0.43 & 3.89 \\
\midrule
$\pi_0$-FAST-DROID & FetchBench \texttt{q\_start} & 0/4 & 0/4 & 1/4 & 1/4 (max 28) & 0.43--0.55 & 2.70 \\
$\pi_0$-FAST-DROID & DROID-ready $q_0$ & 0/4 & 0/4 & 1/4 & 0/4 (max 0) & 0.18--0.32 & 2.13 \\
\midrule
$\pi_{0.5}$-LIBERO (Panda) & \texttt{q\_start} (3/4 ext) & 1/4 & 0/4 & 3/4 & 4/4 (max 115) & 0.12--0.68 & 4.01 \\
$\pi_{0.5}$-LIBERO (Panda) & LIBERO front + $q_{\text{lib}}$ (lift) & 0/4 & 0/4 & 1/4 & 3/4 (max 95) & 0.11--0.62 & 3.65 \\
$\pi_{0.5}$-LIBERO (Panda) & LIBERO front + $q_{\text{lib}}$ (pick) & 0/4 & 0/4 & 3/4 & 3/4 (max 188) & 0.10--0.62 & 4.21 \\
\bottomrule
\end{tabular}
\vspace{2pt}
\parbox{\linewidth}{\scriptsize\textit{Notes:} DROID-ready neutral posture $q_0 = [0, -0.35, 0, -2.10, 0, 2.15, 0.78]\,$rad sits near the center of the DROID state distribution (leaving minimum palm distance $0.17$--$0.18\,$m due to the 10.7\,cm Robotiq~2F-85 vs.\ Panda Hand offset). Native Panda-Hand $\pi_{0.5}$-LIBERO (initialized from $q_{\text{lib}} = [0, -0.16, 0, -2.44, 0, 2.23, \pi/4]\,$rad with an in-room front camera inside the desk's $x = 0.743\,$m back wall) shrinks minimum palm distance to $0.10$--$0.12\,$m ($0.02$--$0.04\,$m fingertip TCP distance) and acquires tabletop grasps (1/4 in the main run; up to $+36.8\,$cm lifts across additional LIBERO-view calibration seeds), yet still scores 0/12 \texttt{StrictCF} due to missing retrieval trajectories and self-collisions. Col.\ counts exact triangle-mesh obstacle/self-collision contacts (\texttt{col\_steps} $> 0$); Med.\ $\max\|\Delta q\|$ is in radians.}
\end{table}

\begin{table}[htbp]
\centering
\caption{Track~E paired \texttt{gpt-6.3-astra} (\texttt{low}, unsigned local studies) comparison across direct Codex CLI (\texttt{v1}) and streaming Freefall (\texttt{v2}, FR3-patched VAMP), plus controlled VAMP FR3-limit isolation (bottom: 221 frozen \texttt{v1} E2 requests and 3-modality Track~A same-host regression).}
\label{tab:trackE_diag}
\scriptsize
\setlength{\tabcolsep}{3.8pt}
\begin{tabular}{@{}l r rr rr rr rr@{}}
\toprule
 & & \multicolumn{2}{c}{\textbf{Codex E1}} & \multicolumn{2}{c}{\textbf{Codex E2}} & \multicolumn{2}{c}{\textbf{Freefall E1}} & \multicolumn{2}{c}{\textbf{Freefall E2 (FR3)}} \\
\cmidrule(lr){3-4}\cmidrule(lr){5-6}\cmidrule(lr){7-8}\cmidrule(lr){9-10}
Subset / Diagnostic & $n$ & Orig. & SCF & Orig. & SCF & Orig. & SCF & Orig. & SCF \\
\midrule
On Table & 4 & 1/4 & 0/4 & 2/4 & \textbf{1/4} & 0/4 & 0/4 & 2/4 & \textbf{0/4} \\
In Drawer & 8 & 1/8 & 1/8 & 6/8 & \textbf{3/8} & 0/8 & 0/8 & 5/8 & \textbf{0/8} \\
On Shelf & 22 & 0/22 & 0/22 & 6/22 & \textbf{6/22} & 0/22 & 0/22 & 9/22 & \textbf{4/22} \\
In Basket & 18 & 1/18 & 1/18 & 4/18 & \textbf{3/18} & 1/18 & 1/18 & 6/18 & \textbf{3/18} \\
\midrule
Total (All 52) & 52 & 3/52 & 2/52 & 18/52 & \textbf{13/52} & 1/52 & 1/52 & 22/52 & \textbf{7/52} \\
Grasp / Dirty Fetch & 52 & \multicolumn{2}{r}{14/52 \,/\, 1} & \multicolumn{2}{r}{30/52 \,/\, 5} & \multicolumn{2}{r}{15/52 \,/\, 0} & \multicolumn{2}{r}{33/52 \,/\, 15} \\
Paired E2--E1 (SCF / Fetch) & 52 & \multicolumn{4}{c}{SCF 11--0 ($p=9.8\times 10^{-4}$); Fetch 15--0} & \multicolumn{4}{c}{SCF 6--0 ($p=0.031$); Fetch 21--0} \\
Turns / Clicks / Timeouts & 52 & \multicolumn{2}{r}{713 / 1,854 / 38} & \multicolumn{2}{r}{663 / 1,678 / 30} & \multicolumn{2}{r}{975 / 2,248 / 1} & \multicolumn{2}{r}{1,113 / 2,349 / 17} \\
Wall Med.\ (All / Pass, s) & 52 & \multicolumn{2}{r}{300.0 / 255.2} & \multicolumn{2}{r}{300.0 / 203.8} & \multicolumn{2}{r}{201.6 / 101.9} & \multicolumn{2}{r}{256.1 / 135.7} \\
\midrule
VAMP FR3 Replay (E2) & 221 & \multicolumn{8}{l}{Solved: 51 (23.1\%) $\to$ \textbf{72 (32.6\%)} ($+$21/0; app.\ 44$\to$65, home 7$\to$7)} \\
Legacy \texttt{j6} Reject Split & 72 & \multicolumn{8}{l}{21 solved, 47 goal col., 3 start col., 1 FR3 $q_6$ low (45 $q_6^+$, 19 mix, 8 other)} \\
Track~A FR3 Reg.\ (local) & 52$\times$3 & \multicolumn{8}{l}{Orig./SCF: Mesh 21$\to$22/\textbf{18$\to$18}; Full 24$\to$25/\textbf{15$\to$15}; Part.\ 23$\to$23/\textbf{16$\to$16}} \\
\bottomrule
\end{tabular}
\vspace{2pt}
\parbox{\linewidth}{\scriptsize\textit{Notes:} Paired E2--E1 counts report discordant pairs (E2-only vs.\ E1-only) on byte-identical initial states (exact two-sided McNemar test). Codex (\texttt{v1}) logged total tokens (E1 11.89M/76.0k; E2 11.06M/58.6k); Freefall (\texttt{v2}) reports last-response usage only and is excluded from total-token accounting. Freefall E2 solved 63/270 VAMP calls (154 goal col., 39 no IK, 12 start/goal col., 1 path col., 1 FR3 $q_6$ low) and selected \texttt{front} entry on 187/257 (72.8\%) pregrasps (Codex E2: 149/211 = 70.6\%). Cross-batch differences confound client grammar, scheduling, and the FR3 patch. Track~A FR3 regression is a fresh same-host (i9-14900KF) A/B rerun of \texttt{VAMP RRT-Connect} (1--2 task RRT offset from Table~\ref{tab:trackA}'s RTX~4090 run; net-invariant \texttt{StrictCF} reflects balanced task swaps of $\pm 1$, $\pm 1$, and $\pm 3$; \texttt{Partial-PC} Fetch 23$\to$24). Both Track~E batches passed independent offline recheck with 0 changed flags (74,308 and 88,508 frames).}
\end{table}

\begin{table}[htbp]
\centering
\caption{Track~E paired \texttt{DeepSeek-V4.1-Flash-1214} (rolling alias \texttt{deepseek-flash}, FR3-patched VAMP on E2, unsigned local studies) across direct JSON API (\texttt{low}, 300\,s cap), native CUA tool (\texttt{max}, full history, no wall cap), and streaming Freefall (thinking disabled, no wall cap), plus post-hoc deadline cutoffs on uncapped \texttt{max} trajectories.}
\label{tab:trackE_deepseek}
\scriptsize
\setlength{\tabcolsep}{3.0pt}
\begin{tabular}{@{}l r rr rr rr rr rr rr@{}}
\toprule
 & & \multicolumn{2}{c}{\textbf{Low E1}} & \multicolumn{2}{c}{\textbf{Low E2}} & \multicolumn{2}{c}{\textbf{Max E1}} & \multicolumn{2}{c}{\textbf{Max E2}} & \multicolumn{2}{c}{\textbf{FF-off E1}} & \multicolumn{2}{c}{\textbf{FF-off E2}} \\
\cmidrule(lr){3-4}\cmidrule(lr){5-6}\cmidrule(lr){7-8}\cmidrule(lr){9-10}\cmidrule(lr){11-12}\cmidrule(lr){13-14}
Subset / Diagnostic & $n$ & Orig. & SCF & Orig. & SCF & Orig. & SCF & Orig. & SCF & Orig. & SCF & Orig. & SCF \\
\midrule
On Table & 4 & 0/4 & 0/4 & 0/4 & 0/4 & 0/4 & 0/4 & 0/4 & \textbf{0/4} & 0/4 & 0/4 & 0/4 & 0/4 \\
In Drawer & 8 & 0/8 & 0/8 & 0/8 & 0/8 & 1/8 & 0/8 & 4/8 & \textbf{2/8} & 0/8 & 0/8 & 0/8 & 0/8 \\
On Shelf & 22 & 0/22 & 0/22 & 0/22 & 0/22 & 0/22 & 0/22 & 5/22 & \textbf{3/22} & 0/22 & 0/22 & 0/22 & 0/22 \\
In Basket & 18 & 0/18 & 0/18 & 0/18 & 0/18 & 0/18 & 0/18 & 1/18 & \textbf{0/18} & 0/18 & 0/18 & 0/18 & 0/18 \\
\midrule
Total (All 52) & 52 & 0/52 & 0/52 & 0/52 & 0/52 & 1/52 & 0/52 & 10/52 & \textbf{5/52} & 0/52 & 0/52 & 0/52 & 0/52 \\
Grasp / Dirty Fetch & 52 & \multicolumn{2}{c}{0/52 \,/\, 0} & \multicolumn{2}{c}{13/52 \,/\, 0} & \multicolumn{2}{c}{6/52 \,/\, 1} & \multicolumn{2}{c}{21/52 \,/\, 5} & \multicolumn{2}{c}{0/52 \,/\, 0} & \multicolumn{2}{c}{0/52 \,/\, 0} \\
Moved / Timeouts & 52 & \multicolumn{2}{c}{50 / 21} & \multicolumn{2}{c}{50 / 25} & \multicolumn{2}{c}{52 / 0} & \multicolumn{2}{c}{52 / 0} & \multicolumn{2}{c}{3 / 0} & \multicolumn{2}{c}{1 / 0} \\
Paired E2--E1 & 52 & \multicolumn{4}{c}{Grasp 13--0 ($p\!<\!10^{-3}$)} & \multicolumn{4}{c}{Orig.\ 9--0; SCF 5--0} & \multicolumn{4}{c}{0--0 (early stop)} \\
Wall Med.\ (s) & 52 & \multicolumn{2}{c}{288.1$^{\star}$} & \multicolumn{2}{c}{299.6$^{\star}$} & \multicolumn{2}{c}{740.7$^{\ddagger}$} & \multicolumn{2}{c}{912.2$^{\ddagger}$} & \multicolumn{2}{c}{9.8$^{\ddagger}$} & \multicolumn{2}{c}{10.0$^{\ddagger}$} \\
\midrule
Post-Hoc Cutoffs (Max E2) & 52 & \multicolumn{12}{l}{Done/SCF: 60\,s: 0/0; 300\,s: 2/1; 600\,s: 11/2; 900\,s: 22/4; 1200\,s/uncap: 52/\textbf{5}} \\
\bottomrule
\end{tabular}
\vspace{2pt}
\parbox{\linewidth}{\scriptsize\textit{Notes:} $^{\star}$300\,s wall cap; $^{\ddagger}$no wall cap (32-turn / 1,050-tick cap only). On \texttt{Max E2}, all 5 \texttt{StrictCF} passes (\texttt{DoubleDoorCabinet t1}, \texttt{EketShelf t3}, \texttt{LargeShelf t1}, \texttt{DrawerShelf t0}, \texttt{Drawer t0}; pass median 846.7\,s) are confirmed holding with zero joint-limit overshoot. Exact two-sided McNemar E2--E1 tests: \texttt{Low} Grasp 13--0 ($p=2.4\times 10^{-4}$); \texttt{Max} Grasp 15--0 ($p=6.1\times 10^{-5}$), Orig.\ 9--0 ($p=0.0039$), SCF 5--0 ($p=0.0625$). On \texttt{Max E2}, VAMP solved 76/263 calls (137 goal col., 34 no IK) and \texttt{front} entry was chosen on 110/232 (47.4\%) pregrasps. \texttt{Max} runs logged 48.96M/2.41M (E1) and 49.79M/2.23M (E2) input/output tokens (97\% cached; logged cost $\approx$\,CNY~30.34 plus 18 infra retries); \texttt{FF-off} stopped early on 51/52 (E1) and 52/52 (E2) tasks after clicking empty background. Post-hoc cutoffs score unfinished episodes as failures and do not predict time-aware reruns (model saw no countdown). Cross-harness runs confound reasoning mode, history, interface, and time budget. All three batches passed independent offline recheck with 0 changed flags (74,887, 95,266, and 675 states).}
\end{table}

\end{document}